\PassOptionsToPackage{dvipsnames}{xcolor}
\documentclass[letterpaper]{article}
\usepackage[preprint]{aaai2027}
\usepackage[hyphens]{url}
\usepackage{graphicx}
\usepackage{natbib}
\usepackage{caption}
\usepackage{algorithm}
\usepackage{algorithmic}

\usepackage{newfloat}
\usepackage{listings}
\DeclareCaptionStyle{ruled}{labelfont=normalfont,labelsep=colon,strut=off}
\floatstyle{ruled}
\newfloat{listing}{tb}{lst}{}
\floatname{listing}{Listing}

\usepackage{booktabs}
\usepackage{tikz}
\usetikzlibrary{arrows.meta,positioning,calc,backgrounds}
\usepackage{colortbl}
\newcommand{\sh}{\rowcolor{black!8}}
\newcommand{\shadedtable}{\setlength{\aboverulesep}{0pt}\setlength{\belowrulesep}{0pt}\renewcommand{\arraystretch}{1.18}}

\title{Expertise-Aware Curriculum Planning over Skill Hierarchies under \\Uncertainty about the Learner}
\author {
    Sharmil Basa\textsuperscript{\rm 1},
    Ayush Raj\textsuperscript{\rm 1},
    Keerthana Urella\textsuperscript{\rm 1},
    Rohan Chitnis\textsuperscript{\rm 2},\\
    Nitin Kamra\textsuperscript{\rm 3},
    Alborz Geramifard\textsuperscript{\rm 4}\thanks{This work was done before the author joined LinkedIn.},
    Pulkit Verma\textsuperscript{\rm 1}
}
\affiliations {
    \textsuperscript{\rm 1}Indian Institute of Technology Madras \qquad
    \textsuperscript{\rm 2}Meta AI\\
    \textsuperscript{\rm 3}Meta Reality Labs Research \qquad 
    \textsuperscript{\rm 4}LinkedIn AI Research\\
    \{cs23b014, cs25m015, cs23b031\}@smail.iitm.ac.in, \{ronuchit, nitinkamra\}@meta.com,\\
    agf@linkedin.com, pulkitv@cse.iitm.ac.in
}

\newcommand{\name}{ECP}
\newcommand{\namefull}{Expertise-aware Curriculum Planning}

\usepackage{pgfplots}\pgfplotsset{compat=1.17}
\usepackage{amsmath}
\newtheorem{theorem}{Theorem}
\newtheorem{proposition}{Proposition}
\newtheorem{definition}{Definition}
\newtheorem{lemma}{Lemma}
\newtheorem{corollary}{Corollary}
\newenvironment{proof}[1][Proof]{\par\noindent\emph{#1.} }{\hfill\rule{0.5em}{0.5em}\par\medskip}
\newenvironment{restated}[2]{\par\medskip\noindent\textbf{#1~\ref{#2}}\ \itshape}{\par\medskip}
\definecolor{ecpblue}{HTML}{0072B2}\definecolor{ecporange}{HTML}{D55E00}\definecolor{ecpgreen}{HTML}{007A5A}\definecolor{ecpgray}{HTML}{6B7280}
\usepackage[colorlinks=true,linkcolor=MidnightBlue,anchorcolor=black,citecolor=MidnightBlue,urlcolor=MidnightBlue, pdfborderstyle={/S/U/W 0.5}]{hyperref}
\hypersetup{pdftitle={Expertise-Aware Curriculum Planning over Skill Hierarchies under Uncertainty about the Learner}, pdfauthor={Sharmil Basa, Ayush Raj, Keerthana Urella, Rohan Chitnis, Nitin Kamra, Alborz Geramifard, Pulkit Verma}}
\makeatletter\expandafter\let\csname ver@hyperref.sty\endcsname\relax\makeatother
\begin{document}

\maketitle

\begin{abstract}
It is essential for a teacher to know what a learner can already do in order to teach them efficiently. However, the problem of planning what to teach next under uncertainty about the learner's existing skills is relatively understudied. This paper presents a new approach, Expertise-aware Curriculum Planning (ECP), for computing personalized curricula over hierarchies of skills, where a teacher can either demonstrate a skill or query the learner on it. We formulate this problem as a stochastic shortest path problem over the teacher's beliefs about the learner, and identify structural properties that reduce the size of the search. Theoretical analysis shows that, for the teacher's model of the learner, the proposed heuristic is admissible and the planning problem decomposes exactly into independent sub-problems. Empirical evaluation on robot skills, handwriting, and symbolic hierarchical planning domains shows that this approach efficiently computes personalized curricula that teach simulated learners at a 9--17\% lower cost than fixed curricula when the learners use the teacher's knowledge curve, and at a 2--8\% lower cost for other learners.
\end{abstract}

\section{Introduction}

Teaching a complex skill to a person or a robot is most effective when the teacher adapts to what the learner already knows~\cite{bloom1984two,vanlehn2011relative}. 
E.g., consider a teacher training learners to prepare a solution in a chemistry laboratory, where some learners can already add a liquid to a flask through a funnel, and others have only practiced picking up the glassware. 
How would the teacher determine which skills to demonstrate, which skills to ask the learner about, and in what order? 
Although there is steady progress in assessing what a learner knows and in planning what to teach, the problem of computing curricula that interleave the two under uncertainty about the learner remains largely unaddressed. 
Moreover, as the example above illustrates, a fixed curriculum either re-teaches skills that the learner already knows or spends time on questions that the learner cannot answer.

\begin{figure*}[t]
\centering
\resizebox{\textwidth}{!}{\input{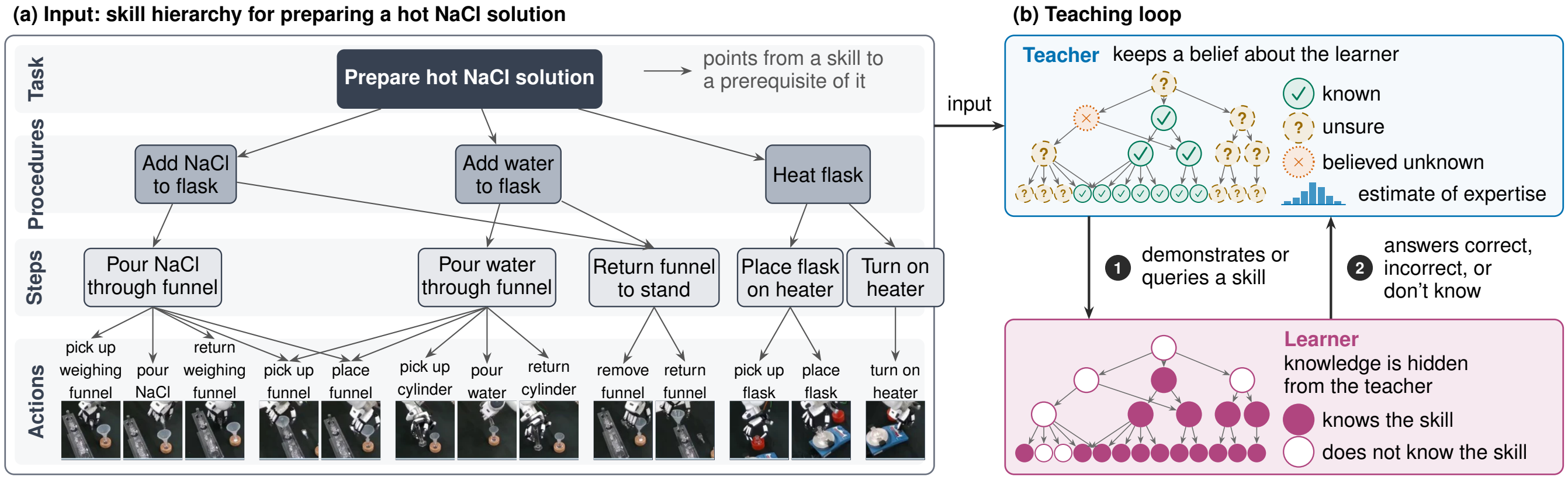}}
\caption{Overview of \namefull{} (\name{}). (a) The input is a hierarchy of skills, shown here for the laboratory task of preparing a hot NaCl solution from the LabDex dataset~\cite{tang2026labdex}, which is used in our evaluation. The image below each robot action is a frame from the LabDex videos. (b) The teacher maintains a belief about each skill and an estimate of the learner's expertise, and plans the next action, which is either a demonstration of a skill or a query on it. The learner's knowledge is hidden from the teacher. Here, a correct answer on the procedure \emph{Add water to flask} has confirmed it, along with its two steps and the corresponding robot actions, while a query on \emph{Add NaCl to flask} was not answered correctly.}
\label{fig:overview}
\end{figure*}

This paper presents a new approach, \namefull{} (\name), for computing personalized curricula over hierarchies of skills~\cite{gagne1968learning} (Fig.~\ref{fig:overview}).
Our approach takes as input a hierarchy that specifies the prerequisites of each skill, such as the procedures of a laboratory task and the steps of each procedure.
At each step, the teacher can either demonstrate a skill, which is costly but ensures the learner acquires it, or query the learner on it, which is cheaper but has an uncertain outcome. 
A learner who knows a skill also knows its prerequisites~\cite{doignon1985spaces}, so a single correct answer on a procedure shows that the learner knows all of its steps.
\name{} models the learner using a single hidden parameter, the learner's expertise, and uses each answer to update the teacher's estimate of it. 
It then plans the next action over the teacher's updated belief using LAO*~\cite{hansen2001lao}, so that the resulting curriculum adapts to the learner as teaching proceeds.

We assume that the hierarchy of skills is available as input, and that a learner acquires a skill once it is demonstrated. 
These are not restrictive assumptions, as such hierarchies are available for many tasks in the form of task decompositions~\cite{erol1994htn} and annotated demonstrations~\cite{gao2014jigsaws}, and a demonstration can be repeated until the learner acquires the skill, with the repetitions counted in its cost. 
Learning such hierarchies from data is an interesting but orthogonal direction of research. 
\name{} does not require data from past learners, as its learner model has a single parameter that is estimated during teaching, so it can be used with a new learner in a new domain.

The main technical problem for \name{} is to compute the next action when the answer to each query depends on the learner's knowledge, which the teacher cannot observe. Since the number of possible knowledge states of a learner can be exponential in the number of skills, naive approaches that maintain a belief over all such states are infeasible. Approaches that select each action by looking one step ahead are tractable. However, they can miss curricula in which a correct answer on one skill makes a later query on a skill that shares its prerequisites worthwhile. \name{} addresses this by (i) representing the teacher's belief compactly using the skills that are known, the skills that are still unsure, and a distribution over the learner's expertise; (ii) decomposing the unsure skills into groups that can be planned for independently; and (iii) using an admissible heuristic derived from the hierarchy to guide the search.

\paragraph{Main contributions} The main contributions of this paper are as follows:
\begin{itemize}
\item We develop an approach that computes personalized curricula over skill hierarchies by interleaving demonstrations and queries under uncertainty about the learner.
\item We formulate this problem as a stochastic shortest path problem over the teacher's beliefs, in which a correct answer confirms a skill together with all of its prerequisites.
\item We present a learner model in which a single parameter, the learner's expertise, determines the probability of each answer to a query. The teacher infers expertise from the learner's answers during teaching, in addition to maintaining its beliefs about individual skills.
\item We present an admissible heuristic for the resulting SSP and prove that this SSP decomposes exactly into independent sub-problems.
\end{itemize}

Related work on the problem addresses assessing what a learner knows~\cite{corbett1994knowledge,falmagne2006assessment} and planning what to teach as a POMDP~\cite{rafferty2016faster,whitehill2018approximately}. However, the former leaves the choice of what to teach to a later step, and the latter treats the skills as unrelated when predicting a learner's answers. Planning over prerequisite graphs has also been studied~\cite{brunskill2010rapid}, but with actions that each target a single skill (see Sec.~\ref{sec:related} for details).

Our empirical evaluation on 37 skill hierarchies from robot skills, handwriting, and hierarchical planning domains shows that: (i) \name{} teaches simulated learners at a 9--17\% lower cost than the best fixed curriculum when they follow its learner model, and at a 2--8\% lower cost for other learners; (ii) using the prerequisites to predict the answers accounts for 62--89\% of the gap that \name{} closes for the learners that follow its model; and (iii) estimating the expertise helps the most for novices.

\section{Preliminaries}
\label{sec:background}

In this section, we present the notation for skill hierarchies and the background on stochastic shortest path problems that our formulation uses.

\paragraph{Skill hierarchies.} A skill hierarchy is a directed acyclic graph $\mathcal{G}=\langle\mathcal{S},R\rangle$, where $\mathcal{S}$ is a finite set of skills and $R\subseteq\mathcal{S}\times\mathcal{S}$ is a set of edges such that $(s,s')\in R$ denotes that $s'$ is a prerequisite of $s$. For a skill $s$, we use $\mathord{\downarrow}s$ to denote the set consisting of $s$ and all of its direct and indirect prerequisites, and $\mathord{\uparrow}s$ to denote the set consisting of $s$ and all the skills that have $s$ as a direct or indirect prerequisite. We use the hierarchy in Fig.~\ref{fig:overview}(a) as a running example, where the task has three procedures as its prerequisites, each procedure has steps as its prerequisites, and each step has robot actions as its prerequisites. E.g., $\mathord{\downarrow}s$ for the procedure \emph{Add water to flask} consists of this procedure, its two steps, and their seven robot actions. The step \emph{Return funnel to stand} and the two robot actions that place the funnel on the flask are also prerequisites of \emph{Add NaCl to flask}. A knowledge state $K^*\subseteq\mathcal{S}$ is the set of skills that a learner knows. Following knowledge space theory~\cite{doignon1985spaces,doignon1999knowledge}, we consider knowledge states that are closed under prerequisites, i.e., if $s\in K^*$ then $\mathord{\downarrow}s\subseteq K^*$. Hence, a learner who knows $s$ knows every skill in $\mathord{\downarrow}s$, and a learner who does not know $s$ does not know any skill in $\mathord{\uparrow}s$.

\paragraph{Stochastic shortest path problems.} A stochastic shortest path (SSP) problem~\cite{bertsekas1991analysis} is a tuple $\langle\mathcal{X},\mathcal{A},T,C,x_0,\mathcal{X}_G\rangle$, where $\mathcal{X}$ is a finite set of states; $\mathcal{A}$ is a finite set of actions; $T(x'\mid x,a)$ is the probability of reaching state $x'$ on executing action $a$ in state $x$; $C(x,a)>0$ is the cost of executing $a$ in $x$; $x_0\in\mathcal{X}$ is the initial state; and $\mathcal{X}_G\subseteq\mathcal{X}$ is a set of goal states. A policy $\pi:\mathcal{X}\to\mathcal{A}$ maps each state to an action, and its value $V^{\pi}(x)$ is the expected total cost of reaching a goal state from $x$ by following $\pi$. A solution to an SSP is an optimal policy $\pi^*$, i.e., a policy that minimizes $V^{\pi}(x_0)$. Its value $V^*$ satisfies the Bellman equation $V^*(x)=\min_{a\in\mathcal{A}}\big[C(x,a)+\sum_{x'\in\mathcal{X}}T(x'\mid x,a)\,V^*(x')\big]$ for every $x\notin\mathcal{X}_G$, with $V^*(x)=0$ for every $x\in\mathcal{X}_G$.

\paragraph{Heuristic search for SSPs.} LAO*~\cite{hansen2001lao} computes an optimal policy for an SSP while evaluating only a subset of its states. It maintains a partial policy from $x_0$, expands the states that are reachable under this policy, and updates the values of their ancestors using dynamic programming. The value of a state that is yet to be expanded is estimated using a heuristic $h$, and LAO* is guaranteed to return an optimal policy when a goal state is reachable from every state and $h$ is admissible, i.e., $h(x)\leq V^*(x)$ for every state $x\in\mathcal{X}$.

\section{Problem Formulation}\label{sec:problem}

In this work, we aim to compute curricula that teach a learner every skill in a given skill hierarchy at a minimum cost, when the teacher cannot observe which of these skills the learner already knows. The teacher can interact with the learner only by demonstrating skills and by querying the learner on them. We formally define this problem as follows.

\begin{definition}
A \emph{curriculum planning task} is a tuple $\langle\mathcal{G},c,\alpha,\gamma,\beta,\Lambda\rangle$, where $\mathcal{G}=\langle\mathcal{S},R\rangle$ is a skill hierarchy; $c$ assigns to each skill $s\in\mathcal{S}$ a cost $c_s>0$ of teaching $s$ to a learner who knows all the prerequisites of $s$; $\alpha$, $\gamma$, and $\beta$ are positive cost weights with $\alpha>\gamma$; and $\Lambda$ is a distribution over learners. A learner $\lambda=\langle K^*,I\rangle$ is drawn from $\Lambda$ and is unknown to the teacher. Here, $K^*\subseteq\mathcal{S}$ is the knowledge state of the learner, and $I\subseteq\mathcal{S}\setminus K^*$ is the set of skills that the learner performs incorrectly. The objective of a curriculum planning task is to reach a state where the teacher knows that $K^*=\mathcal{S}$, using demonstrations and queries of minimum expected total cost.
\end{definition}

We use $c(A)=\sum_{s\in A}c_s$ to denote the cost of a set of skills $A\subseteq\mathcal{S}$, and the set $I$ to capture learners who confuse similar skills. We now define the teacher's belief about the learner and the actions that change it.

\paragraph{Teacher's belief.} The teacher maintains a belief $b=\langle K,U\rangle$, where $K\subseteq\mathcal{S}$ is the set of skills that the teacher knows to be in $K^*$, and $U\subseteq\mathcal{S}\setminus K$ is the set of skills that it is unsure about. The teacher believes that the remaining skills are unknown to the learner, and its initial belief is $b_0=\langle\emptyset,\mathcal{S}\rangle$, i.e., it is unsure about every skill. For a skill $s$, we use $\mathrm{miss}_b(s)=\mathord{\downarrow}s\setminus K$ to denote the skills in $\mathord{\downarrow}s$ that are still outside $K$. E.g., in Fig.~\ref{fig:overview}(b), $\mathrm{miss}_b(s)$ for \emph{Add NaCl to flask} consists of this procedure, the step \emph{Pour NaCl through funnel}, and three of the five robot actions of this step, as the other two are already in $K$.

\paragraph{Actions.} In a belief $b=\langle K,U\rangle$, the teacher can execute one of two actions on a skill $s$. (i) $\textsc{Demo}(s)$ is applicable if $s\notin K$, and it demonstrates $s$ along with the other skills in $\mathrm{miss}_b(s)$ at a cost of $\alpha\,c(\mathrm{miss}_b(s))$. The learner acquires these skills, i.e., $K^*$ becomes $K^*\cup\mathord{\downarrow}s$ and $I$ becomes $I\setminus\mathord{\downarrow}s$, and the belief becomes $\langle K\cup\mathord{\downarrow}s,\,U\setminus\mathord{\downarrow}s\rangle$. (ii) $\textsc{Query}(s)$ is applicable if $s\in U$, and it asks the learner to perform $s$, where the answer is \emph{correct} if $s\in K^*$; \emph{incorrect} if $s\in I$; and \emph{don't know} otherwise. A correct answer costs $\gamma\,c(\mathrm{miss}_b(s))$ and has the same effect on the belief as a demonstration. An incorrect answer has the same cost, a don't-know answer costs $\beta$, and in both cases the belief becomes $\langle K,\,U\setminus\{s\}\rangle$. Since $\gamma<\alpha$, a correct answer on $s$ costs less than a demonstration of $s$, whereas any other answer adds to the cost of the demonstration that is still needed.

\paragraph{Solutions.} A policy $\pi$ for a curriculum planning task maps each sequence of actions and answers to an action that is applicable in the resulting belief. Executing $\pi$ from $b_0$ until $K=\mathcal{S}$ yields a \emph{curriculum} for the learner $\lambda$, and we use $C(\pi,\lambda)$ to denote its total cost. Since $\lambda$ is unknown to the teacher, a solution to a curriculum planning task is a policy that minimizes the expected cost $\mathrm{E}_{\lambda\sim\Lambda}[C(\pi,\lambda)]$. 
\begin{theorem}
Deciding whether a curriculum planning task has a policy with an expected cost of at most a given bound is NP-complete when $\Lambda$ is given as a list of learners with their probabilities, even if no skill has a prerequisite.
\label{thm:hardness}
\end{theorem}
Intuitively, the teacher has to select the queries that identify the learner at the lowest cost, which is as hard as finding an exact cover (see App.~\ref{app:hardness} for the proof). This result is related to the hardness of constructing optimal decision trees~\cite{hyafil1976constructing}. In our setting, the teacher can also demonstrate a skill instead of querying the learner on it, and the cost of a query depends on its answer. The problem is hard due to the dependencies among the skills that a learner knows under an arbitrary $\Lambda$, and it remains hard for a hierarchy with a single level. The problem can be expressed as a partially observable Markov decision process~\cite{kaelbling1998planning} with $\lambda$ as its hidden state, but the number of possible learners can be exponential in $|\mathcal{S}|$. Hence, Sec.~\ref{sec:approach} presents a compact model of the learner and approximates the problem using an SSP over the teacher's beliefs, whose complexity remains open.

\paragraph{Assumptions.} We assume that a learner acquires a skill when it is demonstrated, where the cost $c_s$ covers any repetition that the learner needs, and that it retains the skill during teaching, which is reasonable for short teaching sessions. We also assume that an answer reflects the learner's knowledge, i.e., a learner performs a skill correctly only if it knows the skill. This holds as a query asks the learner to perform the skill and not to select one of a given set of options.

\section{Our Approach}\label{sec:approach}

In this section, we present \name{}, our approach for solving curriculum planning tasks. \name{} interleaves planning and execution (Alg.~\ref{alg:ecp}) by maintaining the teacher's belief $b$ and a distribution $w$ over the learner's expertise. In each iteration, it (i) uses a model of the learner to predict the answers to queries under $w$; (ii) computes the next action by solving the resulting SSP; and (iii) executes this action and uses the learner's answer to update $b$ and $w$. We now discuss the learner model, the estimation of expertise, and the computation of the next action in detail.

\begin{algorithm}[t]
\caption{\namefull{} (\name)}
\label{alg:ecp}
\textbf{Input}: skill hierarchy $\mathcal{G}$; costs $c$; weights $\alpha,\gamma,\beta$; learner $\lambda$\\
\textbf{Output}: curriculum $\sigma$
\begin{algorithmic}[1]
\STATE $b\leftarrow\langle\emptyset,\mathcal{S}\rangle$; $w\leftarrow$ uniform; $\sigma\leftarrow\langle\rangle$
\WHILE{$K\neq\mathcal{S}$}
\STATE $\mathcal{M}_{b,w}\leftarrow$ build\_ssp$(\mathcal{G},c,\alpha,\gamma,\beta,b,w)$
\STATE $a\leftarrow$ next\_action$(\mathcal{M}_{b,w})$
\STATE $o\leftarrow$ execute$(a,\lambda)$; append $a$ to $\sigma$
\STATE $w\leftarrow$ update\_expertise$(w,b,a,o)$
\STATE $b\leftarrow$ update\_belief$(b,a,o)$
\ENDWHILE
\STATE \textbf{return} $\sigma$
\end{algorithmic}
\end{algorithm}

\subsection{Learner Model}
\name{} models a learner using a single parameter, the expertise $E\in[0,1]$, where $E=0$ denotes a learner who knows none of the skills and $E=1$ denotes a learner who knows all of them. The belief $b$ still records what the teacher knows about each skill, and the expertise is used only to predict how the learner will answer a query, i.e., it determines the transition probabilities of the SSP that \name{} solves. For each value of $E$, the model defines a distribution over the learners $\langle K^*,I\rangle$ using the following two components, so that $\Lambda$ is given compactly by a distribution over $E$.

\paragraph{Knowledge curve.} A learner can know a skill $s$ only if it knows all the prerequisites of $s$, and in that case it knows $s$ with probability $f(E,q_s)$. Here, $q_s=1-c_s/c(L(s))$ is the \emph{ease} of $s$, where $L(s)$ is the set of skills at the same level of $\mathcal{G}$ as $s$, so that a skill that accounts for a small share of the cost of its level is easy. Following item response theory~\cite{rasch1960probabilistic,lord1980applications}, we define $f$ as a logistic function of the log-odds of $E$,
\begin{equation}
\mathrm{logit}\,f(E,q)=\kappa\,\big(\mathrm{logit}\,E-\mathrm{logit}\,m(q)\big),
\label{eq:curve}
\end{equation}
where $\mathrm{logit}\,x=\ln\frac{x}{1-x}$; $\kappa$ is a constant; and $m(q)=1/(\kappa(q+\kappa/5))$ is the expertise at which a learner knows a skill of ease $q$ with probability $\frac{1}{2}$. Note that this curve only encodes that a higher expertise or an easier skill makes it more likely that the learner knows the skill, and our evaluation also considers learners that deviate from it.

\paragraph{Confusion.} A learner who knows a set of skills $A$ can confuse some of them with other skills at the same level. We use $\iota(A)$ to denote the probability that the learner performs all the skills in $A$ correctly (App.~\ref{app:confusion}).

\paragraph{Predicted answers.} Consider a query on a skill $s$ in a belief $b=\langle K,U\rangle$. If $\mathrm{miss}_b(s)\not\subseteq U$, the teacher believes that some skill in $\mathord{\downarrow}s$ is unknown to the learner, and the predicted answer is don't know. Otherwise, a learner with expertise $E$ knows all the skills in $\mathrm{miss}_b(s)$ with probability $p_{\mathrm{k}}=\prod_{j\in\mathrm{miss}_b(s)}f(E,q_j)$, and the probabilities of a correct, an incorrect, and a don't-know answer are
\begin{equation}
p_{\mathrm{c}}=p_{\mathrm{k}}\,\iota(\mathrm{miss}_b(s)),\;\; p_{\mathrm{inc}}=p_{\mathrm{k}}-p_{\mathrm{c}},\;\; p_{\mathrm{dk}}=1-p_{\mathrm{k}}.
\label{eq:answers}
\end{equation}
We use $p_o(E;s,b)$ to denote the probability of an answer $o\in\{\mathrm{c},\mathrm{inc},\mathrm{dk}\}$ under this model. Eq.~\ref{eq:answers} treats the skills in $\mathrm{miss}_b(s)$ as independent of the earlier answers. This is an approximation, as a don't-know answer on a skill lowers the probability that the learner knows its prerequisites, and a prerequisite that was demonstrated before it was confirmed is treated as if the learner knew it beforehand (see App.~\ref{app:exact} for the exact probabilities).

\subsection{Estimating Expertise}
As the learner's expertise is hidden, \name{} maintains a distribution $w$ over a fixed set of values of $E$ in $[0,1]$, which is initially uniform (line~1). After a query on $s$ in belief $b$ receives an answer $o$, it updates $w$ (line~6) as $w'(E)\propto w(E)\,p_o(E;s,b)$, i.e., it uses the predicted probability of the answer as an approximate likelihood. Only the answers to queries provide information about $E$, so a demonstration leaves $w$ unchanged. \name{} predicts the answer to a query by averaging over $w$, i.e., $\bar{p}_o(s,b)=\sum_{E}w(E)\,p_o(E;s,b)$. Hence, each answer changes beliefs about the skills the query covers, as well as the predicted answers to all remaining queries. \name{} accounts for this by replanning after every answer (Alg.~\ref{alg:ecp}), and it keeps $w$ fixed while it computes an action.

\subsection{Computing the Next Action}
\paragraph{Reduction to an SSP (line~3).} Given $b$ and $w$, \name{} builds an SSP $\mathcal{M}_{b,w}$ whose states are the beliefs that are reachable from $b$; whose actions, costs, and belief updates are as defined in Sec.~\ref{sec:problem}; whose transition probabilities are $\bar{p}_o(s,b')$ for a query on $s$ in a belief $b'$; whose initial state is $b$; and whose goal states are the beliefs with $K=\mathcal{S}$. Every action removes a skill from $\mathcal{S}\setminus K$ or from $U$, so $\mathcal{M}_{b,w}$ is acyclic and a goal state is reachable from every state. As $w$ is fixed within $\mathcal{M}_{b,w}$ and a new SSP is built after each action, $\mathcal{M}_{b,w}$ accounts for the skills that a query can confirm, but not for the information that its answer provides about $E$.

\paragraph{Pruning.} Let $C=c(\mathrm{miss}_b(s))$. A query on $s$ has an expected cost of $(\bar{p}_{\mathrm{c}}+\bar{p}_{\mathrm{inc}})\,\gamma\,C+\bar{p}_{\mathrm{dk}}\,\beta$, and it can save at most the cost $\alpha\,C$ of demonstrating $s$, and only when the answer is correct. We say that the query is \emph{dominated} in $b$ if its expected cost is at least its expected saving $\bar{p}_{\mathrm{c}}\,\alpha\,C$. \name{} prunes a query in every belief where it is dominated. E.g., in Fig.~\ref{fig:overview}(b), a query on the task is dominated, as \emph{Add NaCl to flask} is believed to be unknown and the predicted answer is don't know. In addition, it removes a query from all the beliefs that are reachable from $b$ if the query is dominated in $b$ even with its optimistic probabilities, i.e., the probabilities that it would have if all the other skills in $\mathord{\downarrow}s$ were known. Neither of these changes $V^*$.

\paragraph{Decomposition.} We say that two skills in $\mathcal{S}\setminus K$ are \emph{linked} in a belief $b$ if both of them are in $\mathrm{miss}_b(s)$ for a query on some $s\in U$ that is not removed. The \emph{components} of $b$ are the sets $M_1,\ldots,M_k$ that partition $\mathcal{S}\setminus K$ such that two skills are in the same set iff they are connected through linked skills. For each $M_i$, let $b_i=\langle\mathcal{S}\setminus M_i,U\cap M_i\rangle$ be the belief in which all the skills outside $M_i$ are known.

\begin{proposition}
Let $V^*$ be the optimal value function of $\mathcal{M}_{b,w}$, and let $M_1,\ldots,M_k$ be the components of $b$, ordered such that every prerequisite of a skill in $M_i$ that is not in $K$ is in $M_1\cup\ldots\cup M_i$. Then $V^*(b)=\sum_{i=1}^{k}V^*(b_i)$, and an action that is optimal in $b_1$ is optimal in $b$.
\label{prop:decomp}
\end{proposition}

Intuitively, the cost of a demonstration is the sum of the costs of the skills it covers. Each query covers skills from a single component, so within $\mathcal{M}_{b,w}$, where $w$ is fixed, the costs and the answer probabilities of a component are unaffected by the actions taken for another (see App.~\ref{app:proofs} for the proofs of this result and of the pruning rules). \name{} therefore solves one SSP per component and executes an optimal action of the first component. Since each action can further split a component, the SSPs that \name{} solves become smaller as teaching proceeds.

\paragraph{Heuristic.} \name{} uses a heuristic $h(b)=\sum_{j\in\mathcal{S}\setminus K}h_j(b)$ that assigns a cost to each skill outside $K$. Here, $h_j(b)$ is the optimal expected cost of confirming $j$ alone in a relaxed problem, where (i) each action divides its cost among the skills that it covers; (ii) each query that covers $j$ can be asked once and is answered correctly with the highest probability that it can have in any belief; and (iii) $j$ can be demonstrated at any time at its own cost $\alpha\,c_j$ (App.~\ref{app:heuristic}).

\begin{proposition}
The heuristic $h$ is admissible for $\mathcal{M}_{b,w}$, i.e., $h(b')\leq V^*(b')$ for every state $b'$ of $\mathcal{M}_{b,w}$.
\label{prop:admissible}
\end{proposition}

\paragraph{Search (line~4).} \name{} solves the SSP of each component using LAO* with $h$. It uses the cost of demonstrating all the remaining skills as an upper bound on $V^*$, and stops when the gap between the upper and the lower bounds certifies that the policy is within a factor of $1+\varepsilon$ of optimal for this SSP. An action that is within this factor of optimal for the first component is within the same factor of optimal for $\mathcal{M}_{b,w}$ (Corollary~\ref{cor:approx} in App.~\ref{app:proofs}). If LAO* reaches a time limit, \name{} selects the action that is optimal when followed only by demonstrations. $\mathcal{M}_{b,w}$ can also be expressed in PPDDL~\cite{younes2004ppddl} for use with other planners (App.~\ref{app:costs}).

\section{Empirical Evaluation}\label{sec:exp}

We implemented \name{} in Python and evaluated it using simulated learners on 37 skill hierarchies from five families. Our evaluation shows that (i) \name{} teaches at a lower cost than fixed curricula, and most of this reduction comes from accounting for prerequisites when predicting the answers of a learner; (ii) estimating expertise recovers most of the additional reduction that is obtained when the true expertise is known, particularly for novices; (iii) \name{} remains cheaper than fixed curricula for learners that do not follow its learner model; and (iv) planning ahead is cheaper than a one-step lookahead only when the learner model is accurate.

\subsection{Setup}

\paragraph{Domains.} We use skill hierarchies from five families (Table~\ref{tab:domains}). \emph{HTN} hierarchies are derived from eight hierarchical task network (HTN) planning domains of the International Planning Competition~\cite{holler2020hddl}, where each compound task is a skill that has the subtasks of its method as prerequisites, and the primitive actions are the skills without prerequisites. \emph{Omniglot} hierarchies decompose a sentence into words, characters, and stroke primitives obtained from the pen trajectories of three Omniglot alphabets~\cite{lake2015human}. \emph{JIGSAWS} hierarchies decompose a surgical task into maneuvers, gestures, and motion primitives obtained from the gesture transcriptions of the JIGSAWS dataset~\cite{gao2014jigsaws}. \emph{Handwriting} hierarchies decompose words into letters and letters into strokes. The \emph{LabDex} hierarchies decompose four laboratory tasks, such as preparing a hot NaCl solution, into procedures, steps, and the robot actions recorded in the LabDex dataset~\cite{tang2026labdex}, as in Fig.~\ref{fig:overview}(a). In the Omniglot, JIGSAWS, and LabDex hierarchies, 3--50\% of the skills are prerequisites of more than one skill. The costs $c_s$ are a part of each hierarchy (see App.~\ref{app:costs} for the hierarchies and an example from each family).

\begin{table}[t]
\centering\small\shadedtable
\begin{tabular}{lrcccc}
\toprule
Family & \# & $|\mathcal{S}|$ & Levels & Leaves & Max $|\mathord{\downarrow}s|$ \\
\midrule
HTN & 17 & 7--25 & 3--14 & 4--13 & 7--23 \\
\sh Omniglot & 7 & 14--29 & 4 & 4--11 & 14--22 \\
JIGSAWS & 6 & 14--23 & 4 & 4--11 & 14--23 \\
\sh Handwriting & 3 & 7--19 & 3--4 & 4--8 & 7--17 \\
LabDex & 4 & 18--31 & 4 & 10--19 & 18--31 \\
\midrule
All & 37 & 7--31 & 3--14 & 4--19 & 7--31 \\
\bottomrule
\end{tabular}
\caption{Skill hierarchies used in the evaluation. The columns show the number of hierarchies and the ranges of the number of skills, levels, and skills without prerequisites (leaves), and of the size of the largest set $\mathord{\downarrow}s$.}
\label{tab:domains}
\end{table}

\paragraph{Simulated learners.} A learner is generated from a hierarchy in two steps. First, starting from the skills without prerequisites, a skill whose prerequisites are all known is added to $K^*$ with a probability given by a knowledge curve. Second, each pair of skills at the same level, except for the two lowest levels, is confused with probability 0.8, which defines $I$. We use three kinds of learners that differ in the first step. \emph{Logit} learners use the curve in Eq.~\ref{eq:curve} with its right-hand side multiplied by a steepness $\sigma$, which is drawn for each learner from $[0.35,3]$, whereas \name{} assumes $\sigma=1$. We say that these learners follow the learner model of \name{}, as they use its knowledge curve up to this steepness. \emph{Quadratic} learners use a different curve, $f(E,q)=E+(2q-1)\,E\,(1-E)$. \emph{Uniform} learners have a knowledge state that is drawn approximately uniformly from all the sets of skills that are closed under prerequisites, and hence it is independent of the expertise and the ease of a skill. For each hierarchy, we generate 100 learners of each kind, with 20 learners for each $E\in\{0.1,0.3,0.5,0.7,0.9\}$ for the logit and quadratic learners (App.~\ref{app:curves}).

\paragraph{Compared methods.} We compare \name{} with three fixed curricula, with variants of \name{} that differ only in how they predict the answer to a query (Table~\ref{tab:methods}), and with an oracle. \emph{Bottom-up} and \emph{Top-down} query the skills level by level, starting from the skills without prerequisites and from the task, respectively, and demonstrate a skill when its query is not answered correctly. \emph{Random} selects an applicable action uniformly at random. \emph{Oracle} observes $K^*$ and $I$ and demonstrates only the skills that the learner does not know correctly, so its cost is a lower bound on the cost of every method. For each variant of \name{}, we also evaluate a \emph{Greedy} version that replaces LAO* with a one-step lookahead in which all the skills that remain unknown after an action are demonstrated.

\begin{table}[t]
\centering\small\shadedtable
\setlength{\tabcolsep}{4pt}
\begin{tabular}{l>{\raggedright\arraybackslash}p{6.3cm}}
\toprule
Method & Probability that the learner knows all the skills in $\mathrm{miss}_b(s)$ \\
\midrule
Flat & a constant for every query, with $(\bar{p}_{\mathrm{c}},\bar{p}_{\mathrm{inc}},\bar{p}_{\mathrm{dk}})$ set to $(.33,.33,.34)$ or $(.7,0,.3)$ \\
\sh Depth & $p^{\,|\mathrm{miss}_b(s)|}$ with $p=0.7$ for every skill \\
\name{}-Prior & as in \name{}, with $w$ uniform and never updated \\
\sh \name{} & $\sum_E w(E)\prod_{j\in\mathrm{miss}_b(s)}f(E,q_j)$, with $w$ updated after every answer \\
\name{}-True & $\prod_{j\in\mathrm{miss}_b(s)}f(E,q_j)$ for the true $E$ of the learner \\
\bottomrule
\end{tabular}
\caption{\name{} and its variants. All the methods use the same planner and differ only in the learner model that is used to predict the answer to a query on a skill $s$ in a belief $b$.}
\label{tab:methods}
\end{table}

\paragraph{Settings and metrics.} We use $\alpha=10$ and $\gamma=5$, i.e., a correct answer costs half as much as a demonstration of the same skills, and $\beta\in\{10,25,50\}$. \name{} maintains $w$ over 21 equally spaced values of $E$, and it uses $\kappa=3.14$, $\varepsilon=0.01$, and a time limit of 1 second per action. We report the total cost of teaching a learner, averaged over the learners of a hierarchy and then over the hierarchies. We also report the \emph{gap closed} by a method, which is the percentage of the difference between the costs of Bottom-up and Oracle that the method removes. All the experiments were run on a single core of a laptop. All the methods are evaluated on the same learners, and Table~\ref{tab:significance} reports 95\% confidence intervals for the paired differences (App.~\ref{app:significance}).

\subsection{Results}

\begin{table*}[t]
\centering\small\shadedtable
\setlength{\tabcolsep}{3.6pt}
\begin{tabular}{lccccccccc}
\toprule
 & \multicolumn{3}{c}{Logit learners} & \multicolumn{3}{c}{Quadratic learners} & \multicolumn{3}{c}{Uniform learners} \\
\cmidrule(lr){2-4}\cmidrule(lr){5-7}\cmidrule(lr){8-10}
Method & $\beta=10$ & $\beta=25$ & $\beta=50$ & $\beta=10$ & $\beta=25$ & $\beta=50$ & $\beta=10$ & $\beta=25$ & $\beta=50$ \\
\midrule
Oracle & 914 & 914 & 914 & 1135 & 1135 & 1135 & 1169 & 1169 & 1169 \\
\midrule
Bottom-up & 1395 & 1487 & 1639 & 1498 & 1650 & 1903 & 1507 & 1667 & 1935 \\
\sh Top-down & 1582 ($-$39) & 1593 ($-$18) & 1611 (4) & 1600 ($-$28) & 1618 (6) & 1646 (34) & 1607 ($-$30) & 1625 (8) & 1656 (36) \\
Random & 1540 ($-$30) & 1563 ($-$13) & 1601 (5) & 1574 ($-$21) & 1612 (7) & 1675 (30) & 1583 ($-$23) & 1626 (8) & 1696 (31) \\
\midrule
Flat $(.33,.33,.34)$ & 1601 ($-$43) & 1601 ($-$20) & 1601 (5) & 1601 ($-$28) & 1601 (10) & 1601 (39) & 1601 ($-$28) & 1601 (13) & \textbf{1601} (44) \\
\sh Flat $(.7,0,.3)$ & 1434 ($-$8) & 1525 ($-$7) & 1676 ($-$5) & 1503 ($-$1) & 1653 ($-$1) & 1905 (0) & 1509 ($-$1) & 1668 (0) & 1934 (0) \\
Depth & 1284 (23) & 1350 (24) & 1448 (26) & 1439 (16) & 1544 (21) & 1709 (25) & \textbf{1463} (13) & \textbf{1572} (19) & 1751 (24) \\
\sh \name{}-Prior & 1287 (23) & 1354 (23) & 1458 (25) & 1442 (15) & 1550 (20) & 1718 (24) & 1464 (13) & 1575 (19) & 1751 (24) \\
\name{} (ours) & 1271 (26) & 1303 (32) & 1331 (42) & 1436 (17) & 1490 (31) & \textbf{1529} (49) & 1480 (8) & 1573 (19) & 1618 (41) \\
\sh \name{}-True & \textbf{1260} (28) & \textbf{1279} (36) & \textbf{1306} (46) & \textbf{1421} (21) & \textbf{1486} (32) & 1588 (41) & 1464 (13) & 1580 (18) & 1750 (24) \\
\bottomrule
\end{tabular}
\caption{Mean cost of teaching a learner over the 37 hierarchies, with 100 learners per hierarchy and kind of learner. The numbers in parentheses show the gap closed, i.e., the percentage of the difference between Bottom-up and Oracle that a method removes. The lowest cost in each column, excluding Oracle, is in bold.}
\label{tab:main}
\end{table*}

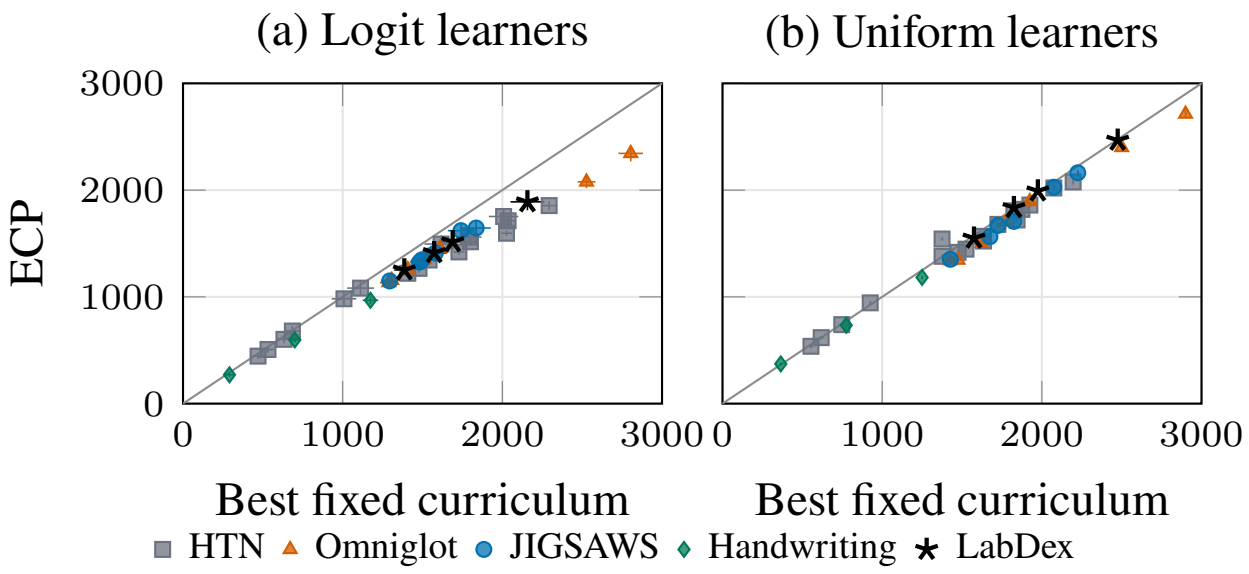
\begin{figure}[t]
\centering
\begin{tikzpicture}
\begin{axis}[name=plog, ylabel={\name{}}, legend to name=pairleg, legend columns=5, legend style={font=\scriptsize, draw=none, column sep=1.5pt, inner sep=0pt}, width=4.75cm, height=3.7cm, xmin=0, xmax=3000, ymin=0, ymax=3000, xtick={0,1000,2000,3000}, ytick={0,1000,2000,3000}, xlabel={Best fixed curriculum}, tick label style={font=\scriptsize}, label style={font=\footnotesize}, title style={font=\footnotesize, yshift=-1.5mm}, grid=major, grid style={black!10}, scaled ticks=false, xticklabel style={/pgf/number format/1000 sep={}}, yticklabel style={/pgf/number format/1000 sep={}}, title={(a) Logit learners}]
\addplot[black!45, forget plot] coordinates {(0,0) (3000,3000)};
\addplot+[only marks, ecpgray, mark=square*, mark size=1.4pt, mark options={solid, fill opacity=0.75}, error bars/.cd, x dir=both, x explicit, y dir=both, y explicit, error bar style={line width=0.3pt}, error mark=none] coordinates {(1112,1082) +- (84,70) (1008,982) +- (77,66) (1408,1221) +- (54,41) (1478,1267) +- (51,41) (1616,1495) +- (103,81) (685,680) +- (52,48) (1800,1516) +- (40,33) (2036,1713) +- (43,32) (532,507) +- (36,30) (1541,1345) +- (65,50) (1790,1560) +- (79,60) (2008,1753) +- (92,71) (2293,1855) +- (47,42) (2026,1596) +- (34,27) (1728,1421) +- (35,27) (470,445) +- (33,27) (632,602) +- (45,37)};
\addlegendentry{HTN}
\addplot+[only marks, ecporange, mark=triangle*, mark size=1.4pt, mark options={solid, fill opacity=0.75}, error bars/.cd, x dir=both, x explicit, y dir=both, y explicit, error bar style={line width=0.3pt}, error mark=none] coordinates {(1289,1134) +- (56,46) (1513,1350) +- (73,60) (2527,2077) +- (56,59) (1608,1454) +- (81,67) (1408,1256) +- (65,55) (1307,1155) +- (58,48) (2804,2344) +- (77,75)};
\addlegendentry{Omniglot}
\addplot+[only marks, ecpblue, mark=*, mark size=1.4pt, mark options={solid, fill opacity=0.75}, error bars/.cd, x dir=both, x explicit, y dir=both, y explicit, error bar style={line width=0.3pt}, error mark=none] coordinates {(1495,1346) +- (66,55) (1294,1149) +- (53,46) (1741,1620) +- (83,74) (1482,1326) +- (62,53) (1836,1645) +- (91,73) (1580,1410) +- (71,59)};
\addlegendentry{JIGSAWS}
\addplot+[only marks, ecpgreen, mark=diamond*, mark size=1.4pt, mark options={solid, fill opacity=0.75}, error bars/.cd, x dir=both, x explicit, y dir=both, y explicit, error bar style={line width=0.3pt}, error mark=none] coordinates {(291,270) +- (26,20) (700,597) +- (39,27) (1174,968) +- (49,35)};
\addlegendentry{Handwriting}
\addplot+[only marks, black, mark=star, mark size=2.2pt, line width=0.8pt, mark options={solid, fill opacity=0.75}, error bars/.cd, x dir=both, x explicit, y dir=both, y explicit, error bar style={line width=0.3pt}, error mark=none] coordinates {(2157,1890) +- (106,79) (1689,1516) +- (89,71) (1573,1414) +- (79,65) (1386,1252) +- (63,53)};
\addlegendentry{LabDex}
\end{axis}
\begin{axis}[at={(plog.east)}, anchor=west, xshift=4mm, yticklabels={}, width=4.75cm, height=3.7cm, xmin=0, xmax=3000, ymin=0, ymax=3000, xtick={0,1000,2000,3000}, ytick={0,1000,2000,3000}, xlabel={Best fixed curriculum}, tick label style={font=\scriptsize}, label style={font=\footnotesize}, title style={font=\footnotesize, yshift=-1.5mm}, grid=major, grid style={black!10}, scaled ticks=false, xticklabel style={/pgf/number format/1000 sep={}}, yticklabel style={/pgf/number format/1000 sep={}}, title={(b) Uniform learners}]
\addplot[black!45, forget plot] coordinates {(0,0) (3000,3000)};
\addplot+[only marks, ecpgray, mark=square*, mark size=1.4pt, mark options={solid, fill opacity=0.75}, error bars/.cd, x dir=both, x explicit, y dir=both, y explicit, error bar style={line width=0.3pt}, error mark=none] coordinates {(1375,1542) +- (0,16) (1375,1380) +- (0,18) (1475,1417) +- (0,22) (1525,1447) +- (0,24) (1825,1806) +- (0,28) (925,944) +- (0,17) (1725,1679) +- (0,18) (1925,1860) +- (0,20) (618,618) +- (14,16) (1625,1567) +- (0,17) (1875,1820) +- (0,19) (2075,2020) +- (0,12) (2196,2076) +- (1,25) (1845,1720) +- (7,16) (1635,1523) +- (7,20) (554,537) +- (15,20) (747,740) +- (20,24)};
\addplot+[only marks, ecporange, mark=triangle*, mark size=1.4pt, mark options={solid, fill opacity=0.75}, error bars/.cd, x dir=both, x explicit, y dir=both, y explicit, error bar style={line width=0.3pt}, error mark=none] coordinates {(1425,1340) +- (0,26) (1775,1703) +- (0,31) (2500,2400) +- (0,29) (1925,1894) +- (0,17) (1625,1503) +- (0,32) (1475,1345) +- (0,30) (2900,2713) +- (0,40)};
\addplot+[only marks, ecpblue, mark=*, mark size=1.4pt, mark options={solid, fill opacity=0.75}, error bars/.cd, x dir=both, x explicit, y dir=both, y explicit, error bar style={line width=0.3pt}, error mark=none] coordinates {(1725,1669) +- (0,23) (1427,1352) +- (3,23) (2075,2027) +- (0,24) (1675,1564) +- (0,28) (2225,2162) +- (0,25) (1825,1707) +- (0,32)};
\addplot+[only marks, ecpgreen, mark=diamond*, mark size=1.4pt, mark options={solid, fill opacity=0.75}, error bars/.cd, x dir=both, x explicit, y dir=both, y explicit, error bar style={line width=0.3pt}, error mark=none] coordinates {(365,372) +- (9,12) (775,734) +- (0,16) (1250,1182) +- (0,16)};
\addplot+[only marks, black, mark=star, mark size=2.2pt, line width=0.8pt, mark options={solid, fill opacity=0.75}, error bars/.cd, x dir=both, x explicit, y dir=both, y explicit, error bar style={line width=0.3pt}, error mark=none] coordinates {(2475,2467) +- (0,21) (1975,1992) +- (0,7) (1825,1836) +- (0,15) (1575,1550) +- (0,15)};
\end{axis}
\end{tikzpicture}\\[-1mm]
\pgfplotslegendfromname{pairleg}
\caption{Mean cost of \name{} and of the best fixed curriculum for each hierarchy, with $\beta=25$. \name{} has a lower cost for the points below the diagonal. The error bars show 95\% confidence intervals.}
\label{fig:paired}
\end{figure}

\paragraph{Comparison with fixed curricula.} \name{} has a lower cost than all three fixed curricula for all the kinds of learners and all the values of $\beta$ (Table~\ref{tab:main}), and demonstrating every skill is cheaper than \name{} in only one of the nine settings. Compared to the best fixed curriculum in each setting, its cost is 9--17\% lower for logit learners, which follow its learner model, and 2--8\% lower for quadratic and uniform learners, which deviate from it. It closes 26--42\% of the gap between Bottom-up and Oracle for logit learners, and these reductions are statistically significant in all nine settings. For $\beta=25$, \name{} has a lower mean cost than the best fixed curriculum on all 37 hierarchies for logit learners, and on 31 of them for uniform learners (Fig.~\ref{fig:paired}).

\paragraph{Effect of the prerequisite structure.} Flat, which predicts the same answer probabilities for every query, is not better than the fixed curricula. With $(.33,.33,.34)$, it finds every query too costly and demonstrates every skill, and with $(.7,0,.3)$, it queries almost every skill, and its cost is within 3\% of that of Bottom-up. In contrast, Depth closes 23--26\% of the gap for logit learners using only the number of skills that a query covers, and this result changes by less than 0.4\% for $p\in\{0.3,0.5,0.7,0.9\}$. The reason for this difference is that Flat asks fewer queries than Bottom-up, but as many of them are not answered correctly. In contrast, Depth avoids queries about skills with many unconfirmed prerequisites and reduces the number of don't-know answers from 6.1 to 4.3 per learner (Table~\ref{tab:queries}).

\begin{table}[t]
\centering\small\shadedtable
\setlength{\tabcolsep}{3.2pt}
\begin{tabular}{lcccccccc}
\toprule
 & \multicolumn{4}{c}{$\beta=10$} & \multicolumn{4}{c}{$\beta=50$} \\
\cmidrule(lr){2-5}\cmidrule(lr){6-9}
Method & Q & C & I & DK & Q & C & I & DK \\
\midrule
Bottom-up & 17.8 & 10.1 & 1.6 & 6.1 & 17.8 & 10.1 & 1.6 & 6.1 \\
\sh Flat $(.7,0,.3)$ & 12.2 & 4.1 & 2.0 & 6.1 & 12.0 & 4.0 & 2.0 & 6.1 \\
Depth & 12.0 & 7.6 & 0.1 & 4.3 & 12.9 & 8.9 & 0.0 & 4.0 \\
\sh \name{}-Prior & 9.8 & 5.2 & 0.1 & 4.5 & 9.1 & 4.9 & 0.0 & 4.2 \\
\name{} & 7.7 & 5.6 & 0.1 & 2.0 & 5.8 & 4.8 & 0.1 & 1.0 \\
\sh \name{}-True & 7.9 & 6.4 & 0.1 & 1.4 & 7.9 & 6.6 & 0.1 & 1.2 \\
\bottomrule
\end{tabular}
\caption{Mean number of queries (Q) per logit learner over the 37 hierarchies, and the number of these queries that received a correct (C), an incorrect (I), and a don't-know (DK) answer.}
\label{tab:queries}
\end{table}

\begin{figure}[t]
\centering
\begin{tikzpicture}
\begin{axis}[name=all, ylabel={Reduction in cost (\%)}, legend to name=expleg, legend columns=4, legend style={font=\scriptsize, draw=none, column sep=1pt, /tikz/every even column/.append style={column sep=4pt}}, legend image post style={scale=0.6}, width=4.75cm, height=3.5cm, xmin=0.05, xmax=0.95, ymin=-5, ymax=62, xtick={0.1,0.3,0.5,0.7,0.9}, ytick={0,20,40,60}, xlabel={Expertise $E$}, tick label style={font=\scriptsize}, label style={font=\footnotesize}, title style={font=\footnotesize, yshift=-1.5mm}, grid=major, grid style={black!10}, cycle list={}, title={(a) All 37 hierarchies}]
\addplot+[ecporange, mark=triangle*, mark size=1.3pt, mark options={solid}, error bars/.cd, y dir=both, y explicit, error bar style={solid, line width=0.5pt}, error mark options={rotate=90, mark size=1.2pt, line width=0.5pt}] coordinates {(0.1,5.9) -= (0,1) += (0,1.1) (0.3,6.3) -= (0,1.2) += (0,1.2) (0.5,9.5) -= (0,2.1) += (0,2.1) (0.7,12.8) -= (0,2.4) += (0,2.3) (0.9,14.1) -= (0,2.7) += (0,2.4)};
\addlegendentry{Depth}
\addplot+[ecpblue, mark=*, line width=1pt, mark size=1.3pt, mark options={solid}, error bars/.cd, y dir=both, y explicit, error bar style={solid, line width=0.5pt}, error mark options={rotate=90, mark size=1.2pt, line width=0.5pt}] coordinates {(0.1,18.4) -= (0,0.6) += (0,0.7) (0.3,5.2) -= (0,1.8) += (0,1.5) (0.5,9.2) -= (0,2.2) += (0,2) (0.7,12.8) -= (0,2.5) += (0,2.4) (0.9,14.6) -= (0,2.6) += (0,2.4)};
\addlegendentry{\name{}}
\addplot+[ecpgreen, mark=diamond*, densely dashed, mark size=1.3pt, mark options={solid}, error bars/.cd, y dir=both, y explicit, error bar style={solid, line width=0.5pt}, error mark options={rotate=90, mark size=1.2pt, line width=0.5pt}] coordinates {(0.1,20.3) -= (0,0.6) += (0,0.7) (0.3,9.4) -= (0,1.1) += (0,1) (0.5,10) -= (0,2) += (0,2.1) (0.7,13.3) -= (0,2.2) += (0,2.4) (0.9,14.7) -= (0,2.7) += (0,2.3)};
\addlegendentry{\name{}-True}
\addplot+[black, mark=x, densely dotted, mark size=1.3pt, mark options={solid}, error bars/.cd, y dir=both, y explicit, error bar style={solid, line width=0.5pt}, error mark options={rotate=90, mark size=1.2pt, line width=0.5pt}] coordinates {(0.1,22.3) -= (0,0.6) += (0,0.7) (0.3,34.4) -= (0,2.4) += (0,2.4) (0.5,44.6) -= (0,3.8) += (0,3.9) (0.7,49.8) -= (0,5.1) += (0,5.2) (0.9,51.7) -= (0,5.8) += (0,5.9)};
\addlegendentry{Oracle}
\end{axis}
\begin{axis}[at={(all.east)}, anchor=west, xshift=4mm, yticklabels={}, width=4.75cm, height=3.5cm, xmin=0.05, xmax=0.95, ymin=-5, ymax=62, xtick={0.1,0.3,0.5,0.7,0.9}, ytick={0,20,40,60}, xlabel={Expertise $E$}, tick label style={font=\scriptsize}, label style={font=\footnotesize}, title style={font=\footnotesize, yshift=-1.5mm}, grid=major, grid style={black!10}, cycle list={}, title={(b) Robot-skill hierarchies}]
\addplot+[ecporange, mark=triangle*, mark size=1.3pt, mark options={solid}, error bars/.cd, y dir=both, y explicit, error bar style={solid, line width=0.5pt}, error mark options={rotate=90, mark size=1.2pt, line width=0.5pt}] coordinates {(0.1,7.2) -= (0,1.7) += (0,1.5) (0.3,5.2) -= (0,0.5) += (0,0.5) (0.5,7.7) -= (0,1.2) += (0,1.3) (0.7,9.8) -= (0,1) += (0,1.2) (0.9,10.6) -= (0,1.1) += (0,1.1)};
\addplot+[ecpblue, mark=*, line width=1pt, mark size=1.3pt, mark options={solid}, error bars/.cd, y dir=both, y explicit, error bar style={solid, line width=0.5pt}, error mark options={rotate=90, mark size=1.2pt, line width=0.5pt}] coordinates {(0.1,18.3) -= (0,0.9) += (0,0.9) (0.3,1.6) -= (0,2.1) += (0,1.9) (0.5,6.5) -= (0,2.5) += (0,2) (0.7,9.9) -= (0,1.6) += (0,1.4) (0.9,11.4) -= (0,1) += (0,1)};
\addplot+[ecpgreen, mark=diamond*, densely dashed, mark size=1.3pt, mark options={solid}, error bars/.cd, y dir=both, y explicit, error bar style={solid, line width=0.5pt}, error mark options={rotate=90, mark size=1.2pt, line width=0.5pt}] coordinates {(0.1,19.9) -= (0,1) += (0,1) (0.3,7) -= (0,0.8) += (0,0.9) (0.5,8.5) -= (0,0.9) += (0,0.9) (0.7,10.8) -= (0,0.8) += (0,0.8) (0.9,11.6) -= (0,0.8) += (0,0.8)};
\addplot+[black, mark=x, densely dotted, mark size=1.3pt, mark options={solid}, error bars/.cd, y dir=both, y explicit, error bar style={solid, line width=0.5pt}, error mark options={rotate=90, mark size=1.2pt, line width=0.5pt}] coordinates {(0.1,22.6) -= (0,1) += (0,1) (0.3,40.2) -= (0,2.3) += (0,2.2) (0.5,52.6) -= (0,2.7) += (0,2.4) (0.7,56.3) -= (0,2.3) += (0,2) (0.9,56.9) -= (0,2.2) += (0,1.9)};
\end{axis}
\end{tikzpicture}\\[-1mm]
\pgfplotslegendfromname{expleg}
\caption{Reduction in the mean cost relative to Bottom-up for logit learners with $\beta=25$, over (a) all the hierarchies and (b) the ten JIGSAWS and LabDex hierarchies. The error bars show 95\% confidence intervals.}
\label{fig:expertise}
\end{figure}
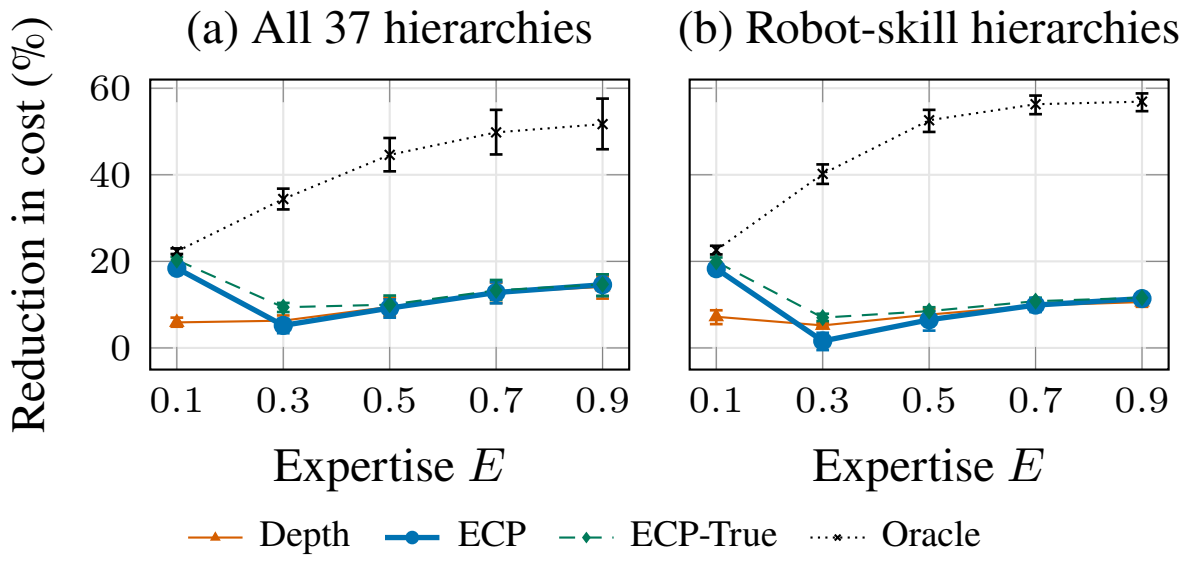

\paragraph{Effect of estimating expertise.} \name{}-Prior is within 0.7\% of Depth in all the settings, so the knowledge curve helps only when the distribution over the expertise is updated. \name{} closes 26--42\% of the gap for logit learners, compared to 28--46\% for \name{}-True and 23--26\% for Depth. Thus, it recovers 56\%, 66\%, and 82\% of the improvement of \name{}-True over Depth for $\beta=10$, $25$, and $50$, respectively. This improvement comes from novices (Fig.~\ref{fig:expertise}): for $E=0.1$, Depth expects some skills to be known and receives don't-know answers for them, whereas \name{} infers, after a few answers, that the learner knows very little and then demonstrates the remaining skills. For $E\geq 0.5$, the costs of the three methods are within 1.0\% of each other. For $E=0.3$, \name{} has a higher cost than Depth on the robot-skill hierarchies (Fig.~\ref{fig:expertise}(b)) and \name{}-True does not, so this is due to the error in the estimate of $E$. The mean of $w$ at the end of teaching is 0.15, 0.28, 0.48, 0.69, and 0.77 for learners with $E=0.1$, $0.3$, $0.5$, $0.7$, and $0.9$, respectively.

\begin{table}[t]
\centering
\shadedtable
\scriptsize
\setlength{\tabcolsep}{2.5pt}
\begin{tabular}{llccc}
\toprule
Learners & $\beta$ & Best fixed & Depth & Greedy \\
\midrule
Logit & 10 & 8.9 [7.5, 10.4] & 1.1 [0.9, 1.3] & 2.2 [1.3, 3.1] \\
\sh Logit & 25 & 12.4 [10.8, 13.8] & 3.5 [2.8, 4.1] & 1.8 [1.1, 2.6] \\
Logit & 50 & 16.9 [15.7, 18.0] & 8.0 [6.8, 9.3] & 1.6 [1.0, 2.2] \\
\sh Quad. & 10 & 4.2 [3.4, 4.9] & 0.2 [$-$0.1, 0.6] & 0.2 [$-$0.1, 0.4] \\
Quad. & 25 & 7.5 [6.8, 8.2] & 3.5 [2.5, 4.5] & $-$0.1 [$-$0.3, 0.1] \\
\sh Quad. & 50 & 7.1 [5.8, 8.2] & 10.5 [9.0, 12.1] & $-$0.1 [$-$0.4, 0.1] \\
Unif. & 10 & 1.8 [0.8, 2.7] & $-$1.2 [$-$1.8, $-$0.5] & 0.0 [$-$0.4, 0.5] \\
\sh Unif. & 25 & 3.2 [2.0, 4.3] & $-$0.1 [$-$1.2, 1.1] & $-$0.2 [$-$0.5, $-$0.0] \\
Unif. & 50 & 2.3 [1.0, 3.4] & 7.6 [6.0, 9.2] & $-$0.2 [$-$0.5, 0.0] \\
\bottomrule
\end{tabular}
\caption{Reduction in the mean cost of \name{} (\%) relative to the best fixed curriculum, to Depth, and to its Greedy version, with 95\% confidence intervals. A negative value denotes a higher cost for \name{}.}
\label{tab:significance}
\end{table}

\paragraph{Learners that deviate from the learner model.} For quadratic learners, \name{} closes 17\%, 31\%, and 49\% of the gap for the three values of $\beta$, and for $\beta=50$ it has a lower cost than \name{}-True. This is because the true $E$ of a quadratic learner is the parameter of a different curve, whereas \name{} estimates the value of $E$ for which its own curve explains the answers of the learner. For uniform learners, whose knowledge is unrelated to the ease of a skill, Depth is as cheap as \name{} for $\beta\leq 25$, and \name{} closes 41\% of the gap for $\beta=50$ compared to 24\% for Depth. In this setting, demonstrating every skill incurs a slightly lower cost than \name{} (1601 vs.\ 1618), indicating that queries have little value for these learners when a don't-know answer is expensive. For $\beta=10$, \name{} has a 1.2\% higher cost than Depth for uniform learners, and for $\beta=25$ their costs do not differ significantly.

\paragraph{Planning ahead.} For logit learners, planning with LAO* reduces the cost of \name{} and \name{}-True by 1.3--2.2\% compared to their Greedy versions (Table~\ref{tab:greedy}), which is statistically significant for all three values of $\beta$. When the learner model is inaccurate, Greedy is often cheaper, by up to 8.3\% for Depth on quadratic learners. This is because LAO* asks more queries to benefit from the correct answers that it expects, and these queries are not answered correctly when the model overestimates what the learner knows, which the approximation in Eq.~\ref{eq:answers} can also cause (App.~\ref{app:exact}). \name{} is less affected, as each such answer updates $w$, and its cost stays within 0.2\% of that of its Greedy version for quadratic and uniform learners. With a 1-second time limit, LAO* reaches the time limit for 0.9--4.6 actions per learner on average. Without a time limit, the Greedy version of \name{} has a 2.6\% higher cost than \name{} for logit learners with $\beta=10$ (App.~\ref{app:results}). LAO* minimizes the expected cost under its belief, so Greedy can still be cheaper for a particular learner.

\begin{table}[t]
\centering\small\shadedtable
\setlength{\tabcolsep}{1.5pt}
\begin{tabular}{lccccccccc}
\toprule
 & \multicolumn{3}{c}{Logit} & \multicolumn{3}{c}{Quadratic} & \multicolumn{3}{c}{Uniform} \\
\cmidrule(lr){2-4}\cmidrule(lr){5-7}\cmidrule(lr){8-10}
Method & 10 & 25 & 50 & 10 & 25 & 50 & 10 & 25 & 50 \\
\midrule
Depth & $+1.5$ & $-0.1$ & $-4.0$ & $-1.0$ & $-3.1$ & $-8.3$ & $-1.3$ & $-3.3$ & $-7.7$ \\
\sh \name{}-Prior & $+1.8$ & $+0.9$ & $-0.1$ & $-0.6$ & $-1.6$ & $-2.5$ & $-0.9$ & $-1.9$ & $-2.8$ \\
\name{} & $+2.2$ & $+1.8$ & $+1.6$ & $+0.2$ & $-0.1$ & $-0.1$ & $0.0$ & $-0.2$ & $-0.2$ \\
\sh \name{}-True & $+2.2$ & $+1.8$ & $+1.3$ & $-0.3$ & $-1.1$ & $-2.2$ & $-1.2$ & $-2.7$ & $-3.5$ \\
\bottomrule
\end{tabular}
\caption{Percentage by which the cost of the Greedy version of a method exceeds the cost of the method, over the 37 hierarchies. The method is cheaper than its Greedy version for positive values. The columns show the kind of learner and the value of $\beta$.}
\label{tab:greedy}
\end{table}

\begin{table}[t]
\centering\small\shadedtable
\setlength{\tabcolsep}{4pt}
\begin{tabular}{lccccccc}
\toprule
 & & \multicolumn{3}{c}{Depth} & \multicolumn{3}{c}{\name{}} \\
\cmidrule(lr){3-5}\cmidrule(lr){6-8}
Family & \# & 10 & 25 & 50 & 10 & 25 & 50 \\
\midrule
HTN & 17 & 28 & 28 & 29 & 31 & 39 & 49 \\
\sh Omniglot & 7 & 25 & 26 & 27 & 28 & 33 & 42 \\
JIGSAWS & 6 & 18 & 19 & 24 & 19 & 23 & 34 \\
\sh Handwriting & 3 & 20 & 21 & 23 & 23 & 32 & 42 \\
LabDex & 4 & 17 & 17 & 22 & 19 & 25 & 35 \\
\bottomrule
\end{tabular}
\caption{Gap closed (\%) by Depth and by \name{} for logit learners, for each family of hierarchies and each value of $\beta$.}
\label{tab:families}
\end{table}

\paragraph{Analysis across hierarchies.} \name{} closes more of the gap than Depth for every family of hierarchies and every value of $\beta$ (Table~\ref{tab:families}). The reduction in cost depends on how many skills a single answer can confirm. Over the 37 hierarchies, the gap closed by Depth for logit learners with $\beta=10$ has a Spearman correlation of 0.75 with the mean size of $\mathord{\downarrow}s$, and that of \name{} with $\beta=50$ has a correlation of 0.85. For $\beta=25$, Depth does not close any of the gap on the HTN hierarchies with a mean size of $\mathord{\downarrow}s$ below 3.5, and it closes 32--51\% of the gap on the Rover, Depots, and Hiking hierarchies, which have more levels, where \name{} closes 56--57\%. On 11 deeper hierarchies with five or six levels and up to 56 skills, \name{} has a 14--17\% lower cost than the best fixed curriculum for logit learners, although LAO* reaches the time limit more often (App.~\ref{app:results}). Finally, even \name{}-True closes at most half of the gap to Oracle. The remaining gap is largest for experts (Fig.~\ref{fig:expertise}), as an incorrect answer on a skill does not show which skills under it are unknown, and finding the few unknown skills takes more queries.

\section{Related Work}\label{sec:related}

\paragraph{Planning what to teach.} Planning the sequence of instructional actions for a learner is a well-studied problem, and \citet{doroudi2019wheres} present a comprehensive review. They find that RL-based approaches that sequence interdependent content have been the least successful with students, and that the successful approaches constrain the learner model using theories of learning. The approaches closest to ours model teaching as a POMDP over the learner's hidden knowledge. \citet{rafferty2016faster} and \citet{whitehill2018approximately} select among teaching and testing actions for learners whose skills are not related by prerequisites. \citet{tio2026hey} learn a policy that selects the next concept to teach in a prerequisite graph. In robotics, \citet{yu2022coach} model the proficiency of a human on independent sub-skills using item response theory, \citet{srivastava2022assistive} select the skills that a learner should practice, and \citet{lee2024closed} interleave demonstrations with tests and adapt to the learner's answers. Automated planning has also been used to compute personalized learning routes for learners with known knowledge~\cite{garrido2012using}. Among these, \citet{rafferty2016faster} choose between teaching and testing actions with different costs, but without a prerequisite hierarchy, whereas \citet{brunskill2010rapid} plan over a prerequisite graph with actions that each target a single skill. In contrast, a single query in our setting can confirm a skill along with all of its prerequisites, and the cost of an action depends on the skills already confirmed.

\paragraph{Assessing what a learner knows.} Knowledge space theory~\cite{doignon1985spaces,falmagne2006assessment} considers knowledge states that are closed under prerequisites, as we do, and its assessment procedures maintain a distribution over these states and select the questions that identify the state of a learner using as few answers as possible~\cite{falmagne1988class}. \citet{tatsuoka2003sequential} and \citet{desmarais2006learned} study the same problem for partially ordered sets of states and of questions, respectively. Bayesian student models over granularity hierarchies~\cite{collins1996adaptive} and with prerequisite links~\cite{carmona2005introducing} use the same two inferences as our teacher, i.e., a learner who knows a skill knows its prerequisites and a learner who does not know a prerequisite is unlikely to know the skill, to shorten a test. Knowledge tracing estimates the skills of a learner from a sequence of answers~\cite{corbett1994knowledge,piech2015deep}, also when the skills are related by prerequisites~\cite{kaser2014beyond}. Item response theory~\cite{rasch1960probabilistic,lord1980applications} relates the probability of a correct answer to the ability of the learner. These approaches solve the orthogonal problem of assessment, where each question has the same cost and teaching is left to a later step. E.g., \citet{dowling1996adaptive} first assess the knowledge state of a learner and then select exercises on the skills at its boundary. In contrast, \name{} stops querying as soon as demonstrating the remaining skills is cheaper.

\paragraph{Sequential testing and troubleshooting.} Outside of teaching, the problem of sequencing tests to minimize the expected cost has been studied extensively, also under precedence constraints among the tests~\cite{unluyurt2004sequential}, and \citet{pattipati1990application} compute optimal test sequences using AO* with admissible heuristics. Decision-theoretic troubleshooting~\cite{heckerman1995decision} additionally chooses, using a myopic approximation, between observing a component and repairing it, which is analogous to our choice between a query and a demonstration. In contrast, the outcome of a query in our setting confirms a set of skills determined by the hierarchy, and the cost of a demonstration depends on the skills already confirmed.

\paragraph{Heuristic search under uncertainty.} \name{} instantiates planning with incomplete information as heuristic search in the space of beliefs~\cite{bonet2000planning}, using LAO*~\cite{hansen2001lao}. Its decomposition is related to AND/OR search for graphical models~\cite{dechter2007and}, where independent subproblems are solved separately, and its heuristic can be viewed as a cost partitioning for SSPs~\cite{klossner2022cost} that is specific to skill hierarchies (see App.~\ref{app:related} for an extended related work).

\section{Conclusion}

We presented \name{}, an approach for computing personalized curricula over a skill hierarchy when the learner's existing skills are unknown to the teacher. \name{} plans over the teacher's beliefs to decide which skills to demonstrate and which to query. It estimates a single parameter, the expertise of the learner, from the learner's answers alone. We showed that the SSP that \name{} solves at each step decomposes exactly into independent components and that the proposed heuristic is admissible for it, which allows LAO* to select each action within a given factor of optimal for the teacher's model. Our evaluation on 37 hierarchies shows that \name{} teaches simulated learners at a 9--17\% lower cost than the best fixed curriculum when the learners follow its learner model, and at a 2--8\% lower cost for other learners. More than half of this reduction comes from using a skill's prerequisites to predict whether a query about it will be answered correctly, and the rest comes from estimating expertise, which helps most for novices.

\paragraph{Limitations.} Our evaluation uses simulated learners. This allowed us to evaluate \name{} on learners whose knowledge is known and who deviate from its learner model in controlled ways, but human learners can make other kinds of errors. \name{} also ignores the information that an answer provides about the expertise when it selects a query. Accounting for it exactly would couple all the skills and remove the decomposition that makes planning feasible, and \name{} instead updates its estimate after every answer. The predictions of \name{} also ignore the earlier don't-know answers, and they treat a prerequisite that was demonstrated in the same way as one that was confirmed, so $\mathcal{M}_{b,w}$ can overestimate the probability of a correct answer (App.~\ref{app:exact}). Finally, we assume that the hierarchy is fixed and that a learner has the same expertise across it, which is reasonable for a hierarchy that describes a single task.

\paragraph{Future Work.} In the future, we plan to evaluate \name{} with human learners, to model demonstrations after which the learner may not have acquired the skill, and to extend \name{} with queries that locate the unknown skills under a skill.

\bibliography{aaai2027}

\begin{thebibliography}{79}
\providecommand{\natexlab}[1]{#1}

\bibitem[{Amir and Engelhardt(2003)}]{amir2003factored}
Amir, E.; and Engelhardt, B. 2003.
\newblock Factored Planning.
\newblock In \emph{Proceedings of the 18th International Joint Conference on
  Artificial Intelligence (IJCAI)}, 929--935.

\bibitem[{Argall et~al.(2009)Argall, Chernova, Veloso, and
  Browning}]{argall2009survey}
Argall, B.~D.; Chernova, S.; Veloso, M.; and Browning, B. 2009.
\newblock A Survey of Robot Learning from Demonstration.
\newblock \emph{Robotics and Autonomous Systems}, 57(5): 469--483.

\bibitem[{Bengio et~al.(2009)Bengio, Louradour, Collobert, and
  Weston}]{bengio2009curriculum}
Bengio, Y.; Louradour, J.; Collobert, R.; and Weston, J. 2009.
\newblock Curriculum Learning.
\newblock In \emph{Proceedings of the 26th International Conference on Machine
  Learning (ICML)}, 41--48.

\bibitem[{Bertsekas and Tsitsiklis(1991)}]{bertsekas1991analysis}
Bertsekas, D.~P.; and Tsitsiklis, J.~N. 1991.
\newblock An Analysis of Stochastic Shortest Path Problems.
\newblock \emph{Mathematics of Operations Research}, 16(3): 580--595.

\bibitem[{Bloom(1984)}]{bloom1984two}
Bloom, B.~S. 1984.
\newblock The 2 Sigma Problem: The Search for Methods of Group Instruction as
  Effective as One-to-One Tutoring.
\newblock \emph{Educational Researcher}, 13(6): 4--16.

\bibitem[{Bonet and Geffner(2000)}]{bonet2000planning}
Bonet, B.; and Geffner, H. 2000.
\newblock Planning with Incomplete Information as Heuristic Search in Belief
  Space.
\newblock In \emph{Proceedings of the 5th International Conference on
  Artificial Intelligence Planning Systems (AIPS)}, 52--61.

\bibitem[{Bonet and Geffner(2003)}]{bonet2003labeled}
Bonet, B.; and Geffner, H. 2003.
\newblock Labeled {RTDP}: Improving the Convergence of Real-Time Dynamic
  Programming.
\newblock In \emph{Proceedings of the 13th International Conference on
  Automated Planning and Scheduling (ICAPS)}, 12--21.

\bibitem[{Bonet and Geffner(2012)}]{bonet2012action}
Bonet, B.; and Geffner, H. 2012.
\newblock Action Selection for {MDPs}: Anytime {AO*} Versus {UCT}.
\newblock In \emph{Proceedings of the 26th AAAI Conference on Artificial
  Intelligence}, 1749--1755.

\bibitem[{Brunskill and Russell(2010)}]{brunskill2010rapid}
Brunskill, E.; and Russell, S. 2010.
\newblock {RAPID}: A Reachable Anytime Planner for Imprecisely-sensed Domains.
\newblock In \emph{Proceedings of the 26th Conference on Uncertainty in
  Artificial Intelligence (UAI)}, 91--100.

\bibitem[{Cakmak and Thomaz(2012)}]{cakmak2012designing}
Cakmak, M.; and Thomaz, A.~L. 2012.
\newblock Designing Robot Learners that Ask Good Questions.
\newblock In \emph{Proceedings of the 7th ACM/IEEE International Conference on
  Human-Robot Interaction (HRI)}, 17--24.

\bibitem[{Carmona et~al.(2005)Carmona, Mill{\'a}n, P{\'e}rez-de-la Cruz,
  Trella, and Conejo}]{carmona2005introducing}
Carmona, C.; Mill{\'a}n, E.; P{\'e}rez-de-la Cruz, J.-L.; Trella, M.; and
  Conejo, R. 2005.
\newblock Introducing Prerequisite Relations in a Multi-layered {B}ayesian
  Student Model.
\newblock In \emph{Proceedings of the 10th International Conference on User
  Modeling (UM)}, volume 3538 of \emph{LNAI}, 347--356.

\bibitem[{Chen et~al.(2018)Chen, Lu, Zheng, and Pian}]{chen2018prerequisite}
Chen, P.; Lu, Y.; Zheng, V.~W.; and Pian, Y. 2018.
\newblock Prerequisite-Driven Deep Knowledge Tracing.
\newblock In \emph{Proceedings of the IEEE International Conference on Data
  Mining (ICDM)}, 39--48.

\bibitem[{Cheng(2009)}]{cheng2009cognitive}
Cheng, Y. 2009.
\newblock When Cognitive Diagnosis Meets Computerized Adaptive Testing:
  {CD-CAT}.
\newblock \emph{Psychometrika}, 74(4): 619--632.

\bibitem[{Clement et~al.(2015)Clement, Roy, Oudeyer, and
  Lopes}]{clement2015multi}
Clement, B.; Roy, D.; Oudeyer, P.-Y.; and Lopes, M. 2015.
\newblock Multi-Armed Bandits for Intelligent Tutoring Systems.
\newblock \emph{Journal of Educational Data Mining}, 7(2): 20--48.

\bibitem[{Collins, Greer, and Huang(1996)}]{collins1996adaptive}
Collins, J.~A.; Greer, J.~E.; and Huang, S.~X. 1996.
\newblock Adaptive Assessment Using Granularity Hierarchies and {B}ayesian
  Nets.
\newblock In \emph{Proceedings of the 3rd International Conference on
  Intelligent Tutoring Systems (ITS)}, volume 1086 of \emph{LNCS}, 569--577.

\bibitem[{Corbett and Anderson(1994)}]{corbett1994knowledge}
Corbett, A.~T.; and Anderson, J.~R. 1994.
\newblock Knowledge Tracing: Modeling the Acquisition of Procedural Knowledge.
\newblock \emph{User Modeling and User-Adapted Interaction}, 4(4): 253--278.

\bibitem[{Dechter and Mateescu(2007)}]{dechter2007and}
Dechter, R.; and Mateescu, R. 2007.
\newblock {AND/OR} Search Spaces for Graphical Models.
\newblock \emph{Artificial Intelligence}, 171(2--3): 73--106.

\bibitem[{Desmarais, Meshkinfam, and Gagnon(2006)}]{desmarais2006learned}
Desmarais, M.~C.; Meshkinfam, P.; and Gagnon, M. 2006.
\newblock Learned Student Models with Item to Item Knowledge Structures.
\newblock \emph{User Modeling and User-Adapted Interaction}, 16(5): 403--434.

\bibitem[{Doignon and Falmagne(1985)}]{doignon1985spaces}
Doignon, J.-P.; and Falmagne, J.-C. 1985.
\newblock Spaces for the Assessment of Knowledge.
\newblock \emph{International Journal of Man-Machine Studies}, 23(2): 175--196.

\bibitem[{Doignon and Falmagne(1999)}]{doignon1999knowledge}
Doignon, J.-P.; and Falmagne, J.-C. 1999.
\newblock \emph{Knowledge Spaces}.
\newblock Berlin: Springer.

\bibitem[{Doroudi, Aleven, and Brunskill(2019)}]{doroudi2019wheres}
Doroudi, S.; Aleven, V.; and Brunskill, E. 2019.
\newblock Where's the Reward? {A} Review of Reinforcement Learning for
  Instructional Sequencing.
\newblock \emph{International Journal of Artificial Intelligence in Education},
  29(4): 568--620.

\bibitem[{Dowling, Hockemeyer, and Ludwig(1996)}]{dowling1996adaptive}
Dowling, C.~E.; Hockemeyer, C.; and Ludwig, A.~H. 1996.
\newblock Adaptive Assessment and Training Using the Neighbourhood of Knowledge
  States.
\newblock In \emph{Proceedings of the 3rd International Conference on
  Intelligent Tutoring Systems (ITS)}, volume 1086 of \emph{LNCS}, 578--586.

\bibitem[{Erol, Hendler, and Nau(1994)}]{erol1994htn}
Erol, K.; Hendler, J.; and Nau, D.~S. 1994.
\newblock {HTN} Planning: Complexity and Expressivity.
\newblock In \emph{Proceedings of the Twelfth National Conference on Artificial
  Intelligence (AAAI)}, 1123--1128.

\bibitem[{Falmagne et~al.(2006)Falmagne, Cosyn, Doignon, and
  Thi{\'e}ry}]{falmagne2006assessment}
Falmagne, J.-C.; Cosyn, E.; Doignon, J.-P.; and Thi{\'e}ry, N. 2006.
\newblock The Assessment of Knowledge, in Theory and in Practice.
\newblock In \emph{Formal Concept Analysis}, volume 3874 of \emph{Lecture Notes
  in Computer Science}, 61--79. Springer.

\bibitem[{Falmagne and Doignon(1988)}]{falmagne1988class}
Falmagne, J.-C.; and Doignon, J.-P. 1988.
\newblock A Class of Stochastic Procedures for the Assessment of Knowledge.
\newblock \emph{British Journal of Mathematical and Statistical Psychology},
  41(1): 1--23.

\bibitem[{Folsom-Kovarik, Sukthankar, and Schatz(2013)}]{folsom2013tractable}
Folsom-Kovarik, J.~T.; Sukthankar, G.; and Schatz, S. 2013.
\newblock Tractable {POMDP} Representations for Intelligent Tutoring Systems.
\newblock \emph{ACM Transactions on Intelligent Systems and Technology}, 4(2):
  1--22.

\bibitem[{Gagn{\'e}(1968)}]{gagne1968learning}
Gagn{\'e}, R.~M. 1968.
\newblock Learning Hierarchies.
\newblock \emph{Educational Psychologist}, 6(1): 1--9.

\bibitem[{Gao et~al.(2014)Gao, Vedula, Reiley, Ahmidi, Varadarajan, Lin, Tao,
  Zappella, B{\'e}jar, Yuh, Chen, Vidal, Khudanpur, and Hager}]{gao2014jigsaws}
Gao, Y.; Vedula, S.~S.; Reiley, C.~E.; Ahmidi, N.; Varadarajan, B.; Lin, H.~C.;
  Tao, L.; Zappella, L.; B{\'e}jar, B.; Yuh, D.~D.; Chen, C. C.~G.; Vidal, R.;
  Khudanpur, S.; and Hager, G.~D. 2014.
\newblock {JHU-ISI} Gesture and Skill Assessment Working Set ({JIGSAWS}): A
  Surgical Activity Dataset for Human Motion Modeling.
\newblock In \emph{MICCAI Workshop: Modeling and Monitoring of Computer
  Assisted Interventions (M2CAI)}.

\bibitem[{Garey and Johnson(1979)}]{garey1979computers}
Garey, M.~R.; and Johnson, D.~S. 1979.
\newblock \emph{Computers and Intractability: A Guide to the Theory of
  {NP}-Completeness}.
\newblock W. H. Freeman.

\bibitem[{Garrido, Morales, and Serina(2012)}]{garrido2012using}
Garrido, A.; Morales, L.; and Serina, I. 2012.
\newblock Using {AI} Planning to Enhance E-Learning Processes.
\newblock In \emph{Proceedings of the 22nd International Conference on
  Automated Planning and Scheduling (ICAPS)}, 47--55.

\bibitem[{Ghonasgi et~al.(2021)Ghonasgi, Mirsky, Narvekar, Masetty, Haith,
  Stone, and Deshpande}]{ghonasgi2021capturing}
Ghonasgi, K.; Mirsky, R.; Narvekar, S.; Masetty, B.; Haith, A.~M.; Stone, P.;
  and Deshpande, A.~D. 2021.
\newblock Capturing Skill State in Curriculum Learning for Human Skill
  Acquisition.
\newblock In \emph{Proceedings of the IEEE/RSJ International Conference on
  Intelligent Robots and Systems (IROS)}, 771--776.

\bibitem[{Golovin and Krause(2011)}]{golovin2011adaptive}
Golovin, D.; and Krause, A. 2011.
\newblock Adaptive Submodularity: Theory and Applications in Active Learning
  and Stochastic Optimization.
\newblock \emph{Journal of Artificial Intelligence Research}, 42: 427--486.

\bibitem[{Guzm{\'a}n, Conejo, and P{\'e}rez-de-la
  Cruz(2007)}]{guzman2007adaptive}
Guzm{\'a}n, E.; Conejo, R.; and P{\'e}rez-de-la Cruz, J.-L. 2007.
\newblock Adaptive Testing for Hierarchical Student Models.
\newblock \emph{User Modeling and User-Adapted Interaction}, 17(1--2):
  119--157.

\bibitem[{Hansen and Zilberstein(2001)}]{hansen2001lao}
Hansen, E.~A.; and Zilberstein, S. 2001.
\newblock {LAO*}: A Heuristic Search Algorithm that Finds Solutions with Loops.
\newblock \emph{Artificial Intelligence}, 129(1--2): 35--62.

\bibitem[{Harris(1960)}]{harris1960lower}
Harris, T.~E. 1960.
\newblock A Lower Bound for the Critical Probability in a Certain Percolation
  Process.
\newblock \emph{Mathematical Proceedings of the Cambridge Philosophical
  Society}, 56(1): 13--20.

\bibitem[{Hayes and Scassellati(2016)}]{hayes2016autonomously}
Hayes, B.; and Scassellati, B. 2016.
\newblock Autonomously Constructing Hierarchical Task Networks for Planning and
  Human-Robot Collaboration.
\newblock In \emph{Proceedings of the IEEE International Conference on Robotics
  and Automation (ICRA)}, 5469--5476.

\bibitem[{Heckerman, Breese, and Rommelse(1995)}]{heckerman1995decision}
Heckerman, D.; Breese, J.~S.; and Rommelse, K. 1995.
\newblock Decision-Theoretic Troubleshooting.
\newblock \emph{Communications of the ACM}, 38(3): 49--57.

\bibitem[{H{\"o}ller et~al.(2020)H{\"o}ller, Behnke, Bercher, Biundo, Fiorino,
  Pellier, and Alford}]{holler2020hddl}
H{\"o}ller, D.; Behnke, G.; Bercher, P.; Biundo, S.; Fiorino, H.; Pellier, D.;
  and Alford, R. 2020.
\newblock {HDDL}: An Extension to {PDDL} for Expressing Hierarchical Planning
  Problems.
\newblock In \emph{Proceedings of the AAAI Conference on Artificial
  Intelligence}, volume~34, 9883--9891.

\bibitem[{Howard(1966)}]{howard1966information}
Howard, R.~A. 1966.
\newblock Information Value Theory.
\newblock \emph{IEEE Transactions on Systems Science and Cybernetics}, 2(1):
  22--26.

\bibitem[{Hunziker et~al.(2019)Hunziker, Chen, Mac~Aodha, Gomez~Rodriguez,
  Krause, Perona, Yue, and Singla}]{hunziker2019teaching}
Hunziker, A.; Chen, Y.; Mac~Aodha, O.; Gomez~Rodriguez, M.; Krause, A.; Perona,
  P.; Yue, Y.; and Singla, A. 2019.
\newblock Teaching Multiple Concepts to a Forgetful Learner.
\newblock In \emph{Advances in Neural Information Processing Systems 32
  (NeurIPS)}.

\bibitem[{Hyafil and Rivest(1976)}]{hyafil1976constructing}
Hyafil, L.; and Rivest, R.~L. 1976.
\newblock Constructing Optimal Binary Decision Trees is {NP}-Complete.
\newblock \emph{Information Processing Letters}, 5(1): 15--17.

\bibitem[{Kaelbling, Littman, and Cassandra(1998)}]{kaelbling1998planning}
Kaelbling, L.~P.; Littman, M.~L.; and Cassandra, A.~R. 1998.
\newblock Planning and Acting in Partially Observable Stochastic Domains.
\newblock \emph{Artificial Intelligence}, 101(1--2): 99--134.

\bibitem[{K{\"a}ser, Klingler, and Gross(2016)}]{kaser2016stop}
K{\"a}ser, T.; Klingler, S.; and Gross, M. 2016.
\newblock When to Stop? {T}owards Universal Instructional Policies.
\newblock In \emph{Proceedings of the 6th International Conference on Learning
  Analytics and Knowledge (LAK)}, 289--298.

\bibitem[{K{\"a}ser et~al.(2014)K{\"a}ser, Klingler, Schwing, and
  Gross}]{kaser2014beyond}
K{\"a}ser, T.; Klingler, S.; Schwing, A.~G.; and Gross, M. 2014.
\newblock Beyond Knowledge Tracing: Modeling Skill Topologies with {Bayesian}
  Networks.
\newblock In \emph{Proceedings of the 12th International Conference on
  Intelligent Tutoring Systems (ITS)}, 188--198.

\bibitem[{Kl{\"o}{\ss}ner et~al.(2022)Kl{\"o}{\ss}ner, Pommerening, Keller, and
  R{\"o}ger}]{klossner2022cost}
Kl{\"o}{\ss}ner, T.; Pommerening, F.; Keller, T.; and R{\"o}ger, G. 2022.
\newblock Cost Partitioning Heuristics for Stochastic Shortest Path Problems.
\newblock In \emph{Proceedings of the 32nd International Conference on
  Automated Planning and Scheduling (ICAPS)}, 193--202.

\bibitem[{Kocsis and Szepesv{\'a}ri(2006)}]{kocsis2006bandit}
Kocsis, L.; and Szepesv{\'a}ri, C. 2006.
\newblock Bandit Based {Monte-Carlo} Planning.
\newblock In \emph{Proceedings of the 17th European Conference on Machine
  Learning (ECML)}, 282--293.

\bibitem[{Lake, Salakhutdinov, and Tenenbaum(2015)}]{lake2015human}
Lake, B.~M.; Salakhutdinov, R.; and Tenenbaum, J.~B. 2015.
\newblock Human-Level Concept Learning through Probabilistic Program Induction.
\newblock \emph{Science}, 350(6266): 1332--1338.

\bibitem[{Lee, Simmons, and Admoni(2024)}]{lee2024closed}
Lee, M.~S.; Simmons, R.; and Admoni, H. 2024.
\newblock Closed-loop Teaching via Demonstrations to Improve Policy
  Transparency.
\newblock arXiv:2406.11850.

\bibitem[{Lord(1980)}]{lord1980applications}
Lord, F.~M. 1980.
\newblock \emph{Applications of Item Response Theory to Practical Testing
  Problems}.
\newblock Hillsdale, NJ: Lawrence Erlbaum Associates.

\bibitem[{Mariani, Pellegrini, and De~Momi(2021)}]{mariani2021skill}
Mariani, A.; Pellegrini, E.; and De~Momi, E. 2021.
\newblock Skill-Oriented and Performance-Driven Adaptive Curricula for Training
  in Robot-Assisted Surgery Using Simulators: A Feasibility Study.
\newblock \emph{IEEE Transactions on Biomedical Engineering}, 68(2): 685--694.

\bibitem[{Mausam and Kolobov(2012)}]{mausam2012planning}
Mausam; and Kolobov, A. 2012.
\newblock \emph{Planning with {Markov} Decision Processes: An {AI}
  Perspective}.
\newblock Morgan \& Claypool.

\bibitem[{McMahan, Likhachev, and Gordon(2005)}]{mcmahan2005bounded}
McMahan, H.~B.; Likhachev, M.; and Gordon, G.~J. 2005.
\newblock Bounded Real-Time Dynamic Programming: {RTDP} with Monotone Upper
  Bounds and Performance Guarantees.
\newblock In \emph{Proceedings of the 22nd International Conference on Machine
  Learning (ICML)}, 569--576.

\bibitem[{Melo, Guerra, and Lopes(2018)}]{melo2018interactive}
Melo, F.~S.; Guerra, C.; and Lopes, M. 2018.
\newblock Interactive Optimal Teaching with Unknown Learners.
\newblock In \emph{Proceedings of the 27th International Joint Conference on
  Artificial Intelligence (IJCAI)}, 2567--2573.

\bibitem[{Meuleau et~al.(1998)Meuleau, Hauskrecht, Kim, Peshkin, Kaelbling,
  Dean, and Boutilier}]{meuleau1998solving}
Meuleau, N.; Hauskrecht, M.; Kim, K.-E.; Peshkin, L.; Kaelbling, L.~P.; Dean,
  T.; and Boutilier, C. 1998.
\newblock Solving Very Large Weakly Coupled {M}arkov Decision Processes.
\newblock In \emph{Proceedings of the 15th National Conference on Artificial
  Intelligence (AAAI)}, 165--172.

\bibitem[{Mu et~al.(2024)Mu, Guo, Xu, Goyal, Su, Fox, and Garg}]{mu2024adademo}
Mu, T.; Guo, Y.; Xu, J.; Goyal, A.; Su, H.; Fox, D.; and Garg, A. 2024.
\newblock {AdaDemo}: Data-Efficient Demonstration Expansion for Generalist
  Robotic Agent.
\newblock \emph{arXiv preprint arXiv:2404.07428}.

\bibitem[{Murray, VanLehn, and Mostow(2004)}]{murray2004looking}
Murray, R.~C.; VanLehn, K.; and Mostow, J. 2004.
\newblock Looking Ahead to Select Tutorial Actions: A Decision-Theoretic
  Approach.
\newblock \emph{International Journal of Artificial Intelligence in Education},
  14(3--4): 235--278.

\bibitem[{Nakagawa, Iwasawa, and Matsuo(2019)}]{nakagawa2019graph}
Nakagawa, H.; Iwasawa, Y.; and Matsuo, Y. 2019.
\newblock Graph-based Knowledge Tracing: Modeling Student Proficiency Using
  Graph Neural Network.
\newblock In \emph{Proceedings of the IEEE/WIC/ACM International Conference on
  Web Intelligence (WI)}, 156--163.

\bibitem[{Narvekar et~al.(2020)Narvekar, Peng, Leonetti, Sinapov, Taylor, and
  Stone}]{narvekar2020curriculum}
Narvekar, S.; Peng, B.; Leonetti, M.; Sinapov, J.; Taylor, M.~E.; and Stone, P.
  2020.
\newblock Curriculum Learning for Reinforcement Learning Domains: A Framework
  and Survey.
\newblock \emph{Journal of Machine Learning Research}, 21(181): 1--50.

\bibitem[{Pattipati and Alexandridis(1990)}]{pattipati1990application}
Pattipati, K.~R.; and Alexandridis, M.~G. 1990.
\newblock Application of Heuristic Search and Information Theory to Sequential
  Fault Diagnosis.
\newblock \emph{IEEE Transactions on Systems, Man, and Cybernetics}, 20(4):
  872--887.

\bibitem[{Pauker and Kassirer(1980)}]{pauker1980threshold}
Pauker, S.~G.; and Kassirer, J.~P. 1980.
\newblock The Threshold Approach to Clinical Decision Making.
\newblock \emph{New England Journal of Medicine}, 302(20): 1109--1117.

\bibitem[{Piech et~al.(2015)Piech, Bassen, Huang, Ganguli, Sahami, Guibas, and
  Sohl-Dickstein}]{piech2015deep}
Piech, C.; Bassen, J.; Huang, J.; Ganguli, S.; Sahami, M.; Guibas, L.~J.; and
  Sohl-Dickstein, J. 2015.
\newblock Deep Knowledge Tracing.
\newblock In \emph{Advances in Neural Information Processing Systems
  (NeurIPS)}, 505--513.

\bibitem[{Rafferty et~al.(2016)Rafferty, Brunskill, Griffiths, and
  Shafto}]{rafferty2016faster}
Rafferty, A.~N.; Brunskill, E.; Griffiths, T.~L.; and Shafto, P. 2016.
\newblock Faster Teaching via {POMDP} Planning.
\newblock \emph{Cognitive Science}, 40(6): 1290--1332.

\bibitem[{Ramachandran, Sebo, and
  Scassellati(2019)}]{ramachandran2019personalized}
Ramachandran, A.; Sebo, S.~S.; and Scassellati, B. 2019.
\newblock Personalized Robot Tutoring Using the Assistive Tutor {POMDP}
  ({AT-POMDP}).
\newblock In \emph{Proceedings of the 33rd AAAI Conference on Artificial
  Intelligence}, 8050--8057.

\bibitem[{Rasch(1960)}]{rasch1960probabilistic}
Rasch, G. 1960.
\newblock \emph{Probabilistic Models for Some Intelligence and Attainment
  Tests}.
\newblock Copenhagen: Danish Institute for Educational Research.

\bibitem[{Siddiqui et~al.(2024)Siddiqui, Gupta, Reddig, and
  MacLellan}]{siddiqui2024htn}
Siddiqui, M.~N.; Gupta, A.; Reddig, J.~M.; and MacLellan, C.~J. 2024.
\newblock {HTN}-Based Tutors: A New Intelligent Tutoring Framework Based on
  Hierarchical Task Networks.
\newblock In \emph{Proceedings of the 11th ACM Conference on Learning @ Scale
  (L@S)}, 491--495.

\bibitem[{Silver and Veness(2010)}]{silver2010pomcp}
Silver, D.; and Veness, J. 2010.
\newblock {Monte-Carlo} Planning in Large {POMDPs}.
\newblock In \emph{Advances in Neural Information Processing Systems 23
  (NeurIPS)}, 2164--2172.

\bibitem[{Singla et~al.(2014)Singla, Bogunovic, Bart{\'o}k, Karbasi, and
  Krause}]{singla2014near}
Singla, A.; Bogunovic, I.; Bart{\'o}k, G.; Karbasi, A.; and Krause, A. 2014.
\newblock Near-Optimally Teaching the Crowd to Classify.
\newblock In \emph{Proceedings of the 31st International Conference on Machine
  Learning (ICML)}.

\bibitem[{Srivastava et~al.(2022)Srivastava, B{\i}y{\i}k, Mirchandani, Goodman,
  and Sadigh}]{srivastava2022assistive}
Srivastava, M.; B{\i}y{\i}k, E.; Mirchandani, S.; Goodman, N.; and Sadigh, D.
  2022.
\newblock Assistive Teaching of Motor Control Tasks to Humans.
\newblock In \emph{Advances in Neural Information Processing Systems 35
  (NeurIPS)}, 28517--28529.

\bibitem[{Tang et~al.(2026)Tang, Chen, Zhang, Yang, Liu, Zhao, Liu, Huang, Du,
  Huang, Deng, Wang, Zhang, and Zhang}]{tang2026labdex}
Tang, Z.; Chen, S.; Zhang, S.; Yang, P.; Liu, Y.; Zhao, W.; Liu, X.; Huang, R.;
  Du, W.; Huang, Y.; Deng, J.; Wang, L.; Zhang, Y.; and Zhang, Y. 2026.
\newblock {LabDex}: A Hierarchical Benchmark for Dexterous Manipulation in
  Laboratories.
\newblock \emph{arXiv preprint arXiv:2608.18618}.

\bibitem[{Tatsuoka and Ferguson(2003)}]{tatsuoka2003sequential}
Tatsuoka, C.; and Ferguson, T. 2003.
\newblock Sequential Classification on Partially Ordered Sets.
\newblock \emph{Journal of the Royal Statistical Society: Series B}, 65(1):
  143--157.

\bibitem[{Tio, Sinha, and Varakantham(2026)}]{tio2026hey}
Tio, S.; Sinha, A.; and Varakantham, P. 2026.
\newblock Hey Chat, Can You Teach Me? {S}tructuring {S}ocratic Dialogue for
  Human Learning in the Wild.
\newblock arXiv:2606.11744.

\bibitem[{Trevizan, Thi{\'e}baux, and Haslum(2017)}]{trevizan2017occupation}
Trevizan, F.; Thi{\'e}baux, S.; and Haslum, P. 2017.
\newblock Occupation Measure Heuristics for Probabilistic Planning.
\newblock In \emph{Proceedings of the 27th International Conference on
  Automated Planning and Scheduling (ICAPS)}, 306--315.

\bibitem[{{\"U}nl{\"u}yurt(2004)}]{unluyurt2004sequential}
{\"U}nl{\"u}yurt, T. 2004.
\newblock Sequential Testing of Complex Systems: A Review.
\newblock \emph{Discrete Applied Mathematics}, 142(1--3): 189--205.

\bibitem[{VanLehn(2011)}]{vanlehn2011relative}
VanLehn, K. 2011.
\newblock The Relative Effectiveness of Human Tutoring, Intelligent Tutoring
  Systems, and Other Tutoring Systems.
\newblock \emph{Educational Psychologist}, 46(4): 197--221.

\bibitem[{Wei, Coolen, and Leus(2013)}]{wei2013sequential}
Wei, W.; Coolen, K.; and Leus, R. 2013.
\newblock Sequential Testing Policies for Complex Systems under Precedence
  Constraints.
\newblock \emph{Expert Systems with Applications}, 40(2): 611--620.

\bibitem[{Whitehill and Movellan(2018)}]{whitehill2018approximately}
Whitehill, J.; and Movellan, J. 2018.
\newblock Approximately Optimal Teaching of Approximately Optimal Learners.
\newblock \emph{IEEE Transactions on Learning Technologies}, 11(2): 152--164.

\bibitem[{Younes and Littman(2004)}]{younes2004ppddl}
Younes, H. L.~S.; and Littman, M.~L. 2004.
\newblock {PPDDL1.0}: An Extension to {PDDL} for Expressing Planning Domains
  with Probabilistic Effects.
\newblock Technical Report CMU-CS-04-167, Carnegie Mellon University.

\bibitem[{Yu et~al.(2022)Yu, Xu, Li, and Hsu}]{yu2022coach}
Yu, C.; Xu, Y.; Li, L.; and Hsu, D. 2022.
\newblock {COACH}: Cooperative Robot Teaching.
\newblock In \emph{Proceedings of the 6th Conference on Robot Learning (CoRL)}.

\bibitem[{Zhu(2015)}]{zhu2015machine}
Zhu, X. 2015.
\newblock Machine Teaching: An Inverse Problem to Machine Learning and an
  Approach Toward Optimal Education.
\newblock In \emph{Proceedings of the AAAI Conference on Artificial
  Intelligence}, 4083--4087.

\end{thebibliography}

\clearpage

\twocolumn[
\begin{center}
  {\LARGE\bfseries Appendix\par}
\end{center}
\vspace{1em}
]
\raggedbottom
\appendix

\section{Complexity of Curriculum Planning}
\label{app:hardness}

This section proves Theorem~\ref{thm:hardness}, which we restate below. We consider the following decision problem: given the hierarchy, the costs, and the weights of a curriculum planning task, a distribution $\Lambda$ given as a list of learners with their probabilities, and a bound $B$, is there a policy whose expected cost is at most $B$?

\begin{restated}{Theorem}{thm:hardness}
Deciding whether a curriculum planning task has a policy with an expected cost of at most a given bound is NP-complete when $\Lambda$ is given as a list of learners with their probabilities, even if no skill has a prerequisite.
\end{restated}

\begin{proof}
\emph{Membership in NP.} Every action removes a skill from $\mathcal{S}\setminus K$ or from $U$, so a policy executes at most $2\,|\mathcal{S}|$ actions for a learner. Hence, it is sufficient to specify the actions of a policy for the sequences of answers that the listed learners give. These form a tree with at most one leaf per learner and a depth of at most $2\,|\mathcal{S}|$, so a policy can be guessed and its expected cost can be computed in polynomial time.

\paragraph{Reduction.} We use a reduction from exact cover by 3-sets~\cite{garey1979computers}: given a set $X$ with $|X|=3\ell$ and subsets $Y_1,\ldots,Y_m$ of $X$ with three elements each, are there $\ell$ of these subsets that are pairwise disjoint? From such an instance, we construct a hierarchy in which no skill has a prerequisite. It has a \emph{test skill} $t_i$ with cost 1 for each subset $Y_i$, and a \emph{reward skill} $r_e$ with cost $R=6\ell (\ell +1)(\ell +2)$ for each element $e\in X$. The weights are $\alpha=2$, $\gamma=1$, and $\beta=1$. With $\delta=1/(2\ell +4)$, the learner $\lambda_0$ has probability $1-\delta$ and knows no skill. For each $e\in X$, the learner $\lambda_e$ has probability $\delta/3\ell$ and knows $r_e$ and the test skills $t_i$ with $e\in Y_i$. No learner performs a skill incorrectly.

As no skill has a prerequisite, $\mathrm{miss}_b(s)=\{s\}$ for every skill $s$ that is not in $K$. Hence, a skill $s$ adds $\gamma\,c_s$ to the cost of a curriculum if a query on it is answered correctly, $\alpha\,c_s$ if it is demonstrated without a query, and $\beta+\alpha\,c_s$ if a query on it is answered with don't know, as it then has to be demonstrated. Let $W=\alpha\,c(\mathcal{S})$ be the cost of demonstrating all the skills, let $d_e$ be the number of subsets that contain $e$, and let $W_e=W-(\alpha-\gamma)(R+d_e)$. No curriculum for $\lambda_e$ costs less than $W_e$, which is the cost of querying the skills that $\lambda_e$ knows and demonstrating the others. We set
\begin{equation*}
B=(1-\delta)\,W+\frac{\delta}{3\ell}\sum_{e\in X}W_e+\ell +\delta .
\end{equation*}

\paragraph{From an exact cover to a policy.} Let $Y_{i_1},\ldots,Y_{i_\ell}$ be pairwise disjoint. The policy queries $t_{i_1},\ldots,t_{i_\ell}$ in this order while the answers are don't know. If all of them are, it demonstrates every skill, so its cost for $\lambda_0$ is $W+\ell$. A learner $\lambda_e$ answers correctly on the test skill of the subset that contains $e$, after at most $\ell -1$ don't-know answers. The policy then queries the reward skills of the three elements of this subset until one is answered correctly, which takes at most two more don't-know answers and identifies the learner. It then queries the remaining skills that $\lambda_e$ knows and demonstrates the others, so its cost for $\lambda_e$ is at most $W_e+\ell +1$. The expected cost of this policy is at most $(1-\delta)(W+\ell)+\frac{\delta}{3\ell}\sum_{e}(W_e+\ell +1)=B$.

\paragraph{From a policy to an exact cover.} Let $\pi$ be a policy with an expected cost of at most $B$, and let $Z$ be the set of skills that $\pi$ queries while all the answers are don't know. The cost of $\pi$ for $\lambda_0$ is $W+|Z|$. We say that an element $e$ is \emph{hit} if $Z$ contains $r_e$ or a test skill $t_i$ with $e\in Y_i$. If $e$ is not hit, $\lambda_e$ gives the same answers as $\lambda_0$, and the cost of $\pi$ for $\lambda_e$ is $W+|Z|\geq W_e+R$. For every other $\lambda_e$, the cost is at least $W_e$. Suppose that some element is not hit. Then the expected cost of $\pi$ is at least $(1-\delta)\,W+\frac{\delta}{3\ell}\big(\sum_{e}W_e+R\big)=B+1-\delta$, as $\delta\,R/3\ell =\ell +1$, which is greater than $B$. Hence, every element is hit. Now suppose that $|Z|\geq \ell +1$. Then the expected cost of $\pi$ is at least $(1-\delta)(W+\ell +1)+\frac{\delta}{3\ell}\sum_{e}W_e=B+1-\delta\,(\ell +2)=B+\frac{1}{2}$. Hence, $Z$ has at most $\ell$ skills that together hit all the $3\ell$ elements. A test skill hits three elements and a reward skill hits one, so $Z$ consists of $\ell$ test skills whose subsets are pairwise disjoint. The construction takes polynomial time.
\end{proof}

The reduction uses a hierarchy with a single level and learners who never answer incorrectly, so the problem is hard due to the selection of the queries that identify the learner, as in the construction of optimal decision trees~\cite{hyafil1976constructing}. This result is for the problem of Sec.~\ref{sec:problem}, where $\Lambda$ is arbitrary. For $\mathcal{M}_{b,w}$, this case is easy. When no skill has a prerequisite, every skill is a component of its own, and by Proposition~\ref{prop:decomp} an optimal policy for $\mathcal{M}_{b,w}$ is obtained by comparing, for each skill, the cost of its demonstration with the expected cost of querying it first. The complexity of solving $\mathcal{M}_{b,w}$ for general hierarchies remains open.

\section{Proofs for Pruning and Decomposition}
\label{app:proofs}

Throughout this appendix, we fix a belief $b_0$ and a distribution $w$, and all beliefs are states of $\mathcal{M}_{b_0,w}$ or of one of its local problems defined below. For a belief $b=\langle K,U\rangle$ and an action $a$ that is applicable in $b$, we use $Q(b,a)$ to denote the expected cost of executing $a$ in $b$ and acting optimally thereafter, so that $V^*(b)=\min_a Q(b,a)$. We use $n(b)=2\,|\mathcal{S}\setminus K|+|U|$, and note that every action leads to a belief with a smaller value of $n$. For a query on $s$ in $b$, we use $p_{\mathrm{k}}(s,b)=\sum_E w(E)\prod_{j\in\mathrm{miss}_b(s)}f(E,q_j)$ if $\mathrm{miss}_b(s)\subseteq U$ and $p_{\mathrm{k}}(s,b)=0$ otherwise, so that $\bar{p}_{\mathrm{c}}=p_{\mathrm{k}}(s,b)\,\iota(\mathrm{miss}_b(s))$ and $\bar{p}_{\mathrm{dk}}=1-p_{\mathrm{k}}(s,b)$. The \emph{optimistic} probabilities of this query are $\hat{p}_s=\sum_E w(E)\,f(E,q_s)$ and $\hat{\iota}_s=\iota(\{s\})$. We assume that $\iota(A)\leq\iota(A')$ whenever $A'\subseteq A$, which holds as $\iota(A)$ is the probability that none of the skills in $A$ is confused. Hence, $p_{\mathrm{k}}(s,b)\leq\hat{p}_s$ and $\iota(\mathrm{miss}_b(s))\leq\hat{\iota}_s$ in every belief $b$ where the query is applicable.

Writing $P=p_{\mathrm{k}}(s,b)$, $\iota=\iota(\mathrm{miss}_b(s))$, and $C=c(\mathrm{miss}_b(s))$, a query on $s$ is dominated in $b$ iff
\begin{equation}
\beta+P\,\big(C\,(\gamma-\iota\,\alpha)-\beta\big)\;\geq\;0,
\label{eq:dominated}
\end{equation}
and it is \emph{removed} in $b$ iff Eq.~\ref{eq:dominated} holds with $\hat{p}_s$ and $\hat{\iota}_s$ in place of $P$ and $\iota$.

\begin{lemma}
\label{lem:removal}
If Eq.~\ref{eq:dominated} holds with $\hat{p}_s$, $\hat{\iota}_s$, and a cost $C$, then it holds with $\hat{p}_s$, $\hat{\iota}_s$, and every cost $C'$ with $0\leq C'\leq C$. Hence, a query that is removed in a belief is removed in every belief in which the cost of its missing skills is not larger.
\end{lemma}

\begin{proof}
If $\gamma\geq\hat{\iota}_s\alpha$, the left-hand side of Eq.~\ref{eq:dominated} is at least $\beta\,(1-\hat{p}_s)\geq 0$ for every $C'\geq 0$. Otherwise, it does not increase with the cost, so its value at $C'$ is at least its value at $C$.
\end{proof}

\begin{lemma}
\label{lem:monotone}
Let $\langle K,U\rangle$ and $\langle K,U'\rangle$ be beliefs with $U'\subseteq U$. Then $V^*(\langle K,U\rangle)\leq V^*(\langle K,U'\rangle)$.
\end{lemma}

\begin{proof}
We use induction on $n(b')$ for $b'=\langle K,U'\rangle$, with $b=\langle K,U\rangle$. If $K=\mathcal{S}$, both values are $0$. Otherwise, let $a$ be an optimal action in $b'$. If $a=\textsc{Demo}(t)$, then $a$ is applicable in $b$ at the same cost, and it leads to $\langle K\cup\mathord{\downarrow}t,U\setminus\mathord{\downarrow}t\rangle$ from $b$ and to $\langle K\cup\mathord{\downarrow}t,U'\setminus\mathord{\downarrow}t\rangle$ from $b'$. By the induction hypothesis, $Q(b,a)\leq Q(b',a)=V^*(b')$. If $a=\textsc{Query}(t)$ and $\mathrm{miss}_{b'}(t)\subseteq U'$, then $a$ has the same costs and probabilities in $b$ and in $b'$, as these depend only on $\mathrm{miss}_{b'}(t)=\mathrm{miss}_b(t)$ and $w$, and the same argument applies to each of its outcomes. Finally, if $a=\textsc{Query}(t)$ and $\mathrm{miss}_{b'}(t)\not\subseteq U'$, then the answer is don't know with probability $1$, so $V^*(b')=\beta+V^*(\langle K,U'\setminus\{t\}\rangle)\geq V^*(b)$ by the induction hypothesis, as $U'\setminus\{t\}\subseteq U$.
\end{proof}

\begin{lemma}
\label{lem:pruning}
Every belief $b$ with $K\neq\mathcal{S}$ has an optimal action that is not a dominated query. Moreover, a query on $s$ that is removed in $b$ is dominated in every belief that is reachable from $b$ and in which it is applicable.
\end{lemma}

\begin{proof}
For the first claim, we use induction on $n(b)$. Let $a$ be an optimal action in $b=\langle K,U\rangle$, and suppose that $a$ is a dominated query on $s$. Let $b^+=\langle K\cup\mathord{\downarrow}s,U\setminus\mathord{\downarrow}s\rangle$ and $b^-=\langle K,U\setminus\{s\}\rangle$ be the beliefs after a correct answer and after any other answer, respectively. $\textsc{Demo}(s)$ is applicable in $b^-$ and leads to $b^+$, so $V^*(b^+)\geq V^*(b^-)-\alpha\,C$. Hence,
\begin{align*}
Q(b,a)={}&(\bar{p}_{\mathrm{c}}+\bar{p}_{\mathrm{inc}})\,\gamma\,C+\bar{p}_{\mathrm{dk}}\,\beta\\
&+\bar{p}_{\mathrm{c}}V^*(b^+)+(1-\bar{p}_{\mathrm{c}})V^*(b^-)\\
\geq{}&(\bar{p}_{\mathrm{c}}+\bar{p}_{\mathrm{inc}})\,\gamma\,C+\bar{p}_{\mathrm{dk}}\,\beta-\bar{p}_{\mathrm{c}}\,\alpha\,C+V^*(b^-)\\
\geq{}&V^*(b^-),
\end{align*}
where the last step holds as the query is dominated. Together with Lemma~\ref{lem:monotone}, this gives $V^*(b^-)=V^*(b)$. By the induction hypothesis, $b^-$ has an optimal action $a'$ that is not a dominated query in $b^-$. If $a'$ is a query on $t$, then $\mathrm{miss}_{b^-}(t)\subseteq U\setminus\{s\}$, as otherwise $p_{\mathrm{k}}(t,b^-)=0$ and the query would be dominated. Thus, $a'$ is applicable in $b$ with the same costs and probabilities as in $b^-$, it is not a dominated query in $b$, and $Q(b,a')\leq Q(b^-,a')=V^*(b)$ by applying Lemma~\ref{lem:monotone} to its outcomes.

For the second claim, let $b'$ be reachable from $b$, with $P'$, $\iota'$, and $C'$ the values for the query on $s$ in $b'$. We have $P'\leq\hat{p}_s$, $\iota'\leq\hat{\iota}_s$, and $C'\leq C$, as actions only add skills to $K$. Let $g=C'(\gamma-\iota'\alpha)-\beta$. If $g\geq 0$, Eq.~\ref{eq:dominated} holds in $b'$. Otherwise, $\beta+P'g\geq\beta+\hat{p}_s\,g$ and $g\geq C'(\gamma-\hat{\iota}_s\alpha)-\beta$. If $\gamma\geq\hat{\iota}_s\alpha$, this gives $\beta+\hat{p}_s\,g\geq\beta\,(1-\hat{p}_s)\geq 0$. If $\gamma<\hat{\iota}_s\alpha$, then $C'(\gamma-\hat{\iota}_s\alpha)\geq C\,(\gamma-\hat{\iota}_s\alpha)$, and $\beta+\hat{p}_s\,g\geq 0$ as the query is removed in $b$.
\end{proof}

\medskip
Lemma~\ref{lem:pruning} implies that pruning does not change $V^*$: by backward induction on $n$, the optimal value of every belief remains the same when dominated queries are not considered, and a removed query is dominated wherever it is applicable.

\paragraph{Local problems.} For a belief $b=\langle K,U\rangle$ and a set $N\subseteq\mathcal{S}\setminus K$, we use $b_N=\langle\mathcal{S}\setminus N,U\cap N\rangle$ to denote the belief in which all the skills outside $N$ are known, so that $b_i=b_{M_i}$ in Proposition~\ref{prop:decomp}. We say that $N$ is \emph{closed} in $b$ if it is a union of components of $b$. We use the following three properties, which follow from the definitions. (P1) If a query on $s\in U$ is not removed in $b$, then $\mathrm{miss}_b(s)$ lies within one component of $b$. If $N$ is closed in $b$ and contains $s$, the query thus has the same costs and probabilities in $b$ and in $b_N$, and each of its outcomes changes $b$ and $b_N$ in the same way. (P2) If $N$ is closed in $b$, the components of $b_N$ are the components of $b$ that are contained in $N$. This holds as a query that is removed in $b$ is also removed in $b_N$, where its optimistic probabilities are the same and $c(\mathrm{miss}_{b_N}(s))\leq c(\mathrm{miss}_b(s))$ (Lemma~\ref{lem:removal}), and all the other queries are unchanged by (P1). (P3) If $N$ is closed in $b$ and $b'=\langle K',U'\rangle$ is reachable from $b$, then $N\setminus K'$ is closed in $b'$, as actions only make the sets $\mathrm{miss}_b(s)$ smaller, and hence the set of queries that are not removed smaller (Lemma~\ref{lem:removal}).

\begin{restated}{Proposition}{prop:decomp}
Let $V^*$ be the optimal value function of $\mathcal{M}_{b,w}$, and let $M_1,\ldots,M_k$ be the components of $b$, ordered such that every prerequisite of a skill in $M_i$ that is not in $K$ is in $M_1\cup\ldots\cup M_i$. Then $V^*(b)=\sum_{i=1}^{k}V^*(b_i)$, and an action that is optimal in $b_1$ is optimal in $b$.
\end{restated}

\begin{proof}
We first show that $V^*(b)\geq\sum_{l}V^*(b_{N_l})$ for every partition of $\mathcal{S}\setminus K$ into sets $N_1,\ldots,N_m$ that are closed in $b$, using induction on $n(b)$. By Lemma~\ref{lem:pruning}, $b$ has an optimal action $a$ that is a demonstration or a query that is not removed.

If $a$ is a query on $s\in N_l$, then by (P1) it has the same costs and probabilities in $b_{N_l}$, and each of its outcomes $b'$ differs from $b$ only on skills in $N_l$. By (P3) and the induction hypothesis, $V^*(b')\geq V^*(b'_{N_l\setminus K'})+\sum_{l'\neq l}V^*(b_{N_{l'}})$, where $b'_{N_l\setminus K'}$ is the corresponding outcome of $a$ in $b_{N_l}$. Taking the expectation over the outcomes gives $V^*(b)=Q(b,a)\geq Q(b_{N_l},a)+\sum_{l'\neq l}V^*(b_{N_{l'}})\geq\sum_{l}V^*(b_{N_l})$.

If $a=\textsc{Demo}(t)$, let $A_l=\mathrm{miss}_b(t)\cap N_l$, so that the cost of $a$ is $\sum_l\alpha\,c(A_l)$ and $a$ leads to a belief $b'$ with $K'=K\cup\mathrm{miss}_b(t)$. By the induction hypothesis, $V^*(b')\geq\sum_l V^*(b'_{N_l\setminus A_l})$. For each $l$, demonstrating the skills of $A_l$ one after another in $b_{N_l}$ charges each skill of $A_l$ exactly once, as $\mathord{\downarrow}u\cap N_l\subseteq A_l$ for every $u\in A_l$, and it leads to $b'_{N_l\setminus A_l}$. Hence, $V^*(b_{N_l})\leq\alpha\,c(A_l)+V^*(b'_{N_l\setminus A_l})$, and summing over $l$ gives $V^*(b)\geq\sum_l V^*(b_{N_l})$.

We now show that $V^*(b)\leq\sum_{i}V^*(b_i)$ for the components $M_1,\ldots,M_k$ of $b$, and that an optimal action $a$ of $b_1$ attains this bound, again using induction on $n(b)$. Due to the ordering of the components, $\mathrm{miss}_b(t)\subseteq M_1$ for every $t\in M_1$. Such an ordering exists. For a query on $s$, the set $\mathrm{miss}_b(s)$ contains every prerequisite of each of its skills that is not in $K$. A component with more than one skill is a union of such sets, so it has the same property and can be placed anywhere in the order. Every other component consists of a single skill, and placing these components after all the others, in an order in which the prerequisites of a skill precede it, satisfies the condition. As $\mathrm{miss}_b(t)\subseteq M_1$ for every $t\in M_1$, the action $a$ is applicable in $b$ with the same costs and probabilities as in $b_1$, and each of its outcomes $b'$ differs from $b$ only on skills in $M_1$. Consider a query on a skill in $M_i$ with $i\geq 2$. If it is not removed in $b$, its missing skills lie within $M_i$ by (P1), so it has the same set of missing skills in $b'$ as in $b$, and it is not removed in $b'$. If it is removed in $b$, it is removed in $b'$ by Lemma~\ref{lem:removal}. Hence, two skills of $M_i$ are linked in $b'$ iff they are linked in $b$, so $M_2,\ldots,M_k$ are components of $b'$, and by (P3) the remaining components $M'_1,\ldots,M'_r$ of $b'$ partition $M_1\setminus K'$. By the induction hypothesis, (P2), and the first part of the proof applied to the corresponding outcome $b'_{M_1\setminus K'}$ of $a$ in $b_1$, we get $V^*(b')\leq\sum_{l}V^*(b'_{M'_l})+\sum_{i\geq 2}V^*(b_i)\leq V^*(b'_{M_1\setminus K'})+\sum_{i\geq 2}V^*(b_i)$. Taking the expectation over the outcomes gives $Q(b,a)\leq Q(b_1,a)+\sum_{i\geq 2}V^*(b_i)=\sum_i V^*(b_i)$. Together with the first part, $V^*(b)=\sum_i V^*(b_i)=Q(b,a)$, so $a$ is optimal in $b$.
\end{proof}

\medskip
\name{} executes an action that is within a factor of $1+\varepsilon$ of optimal for the first component. The following result shows that such an action is within the same factor of optimal for $\mathcal{M}_{b,w}$.

\begin{corollary}
\label{cor:approx}
Let $M_1,\ldots,M_k$ be the components of $b$, ordered as in Proposition~\ref{prop:decomp}, and let $a$ be an action that is applicable in $b_1$. Then $a$ is applicable in $b$ and $Q(b,a)=Q(b_1,a)+\sum_{i=2}^{k}V^*(b_i)$. In particular, if $Q(b_1,a)\leq(1+\varepsilon)\,V^*(b_1)$, then $Q(b,a)\leq V^*(b)+\varepsilon\,V^*(b_1)\leq(1+\varepsilon)\,V^*(b)$.
\end{corollary}

\begin{proof}
The action $a$ is a demonstration of a skill $t\in M_1$ or a query on a skill $t\in U\cap M_1$. Due to the ordering of the components, $\mathrm{miss}_b(t)\subseteq M_1$, so $\mathrm{miss}_{b_1}(t)=\mathord{\downarrow}t\cap M_1=\mathrm{miss}_b(t)$. Hence, $a$ is applicable in $b$ with the same costs and probabilities as in $b_1$, each of its outcomes $b'=\langle K',U'\rangle$ differs from $b$ only on skills in $M_1$, and the corresponding outcome of $a$ in $b_1$ is $b'_{M_1\setminus K'}$. As in the proof of Proposition~\ref{prop:decomp}, $M_2,\ldots,M_k$ are components of $b'$ with $b'_{M_i}=b_i$ for $i\geq 2$, and the remaining components $M'_1,\ldots,M'_r$ of $b'$ partition $M_1\setminus K'$. By (P2), they are the components of $b'_{M_1\setminus K'}$. Applying Proposition~\ref{prop:decomp} to $b'$ and to $b'_{M_1\setminus K'}$ gives
\begin{align*}
V^*(b')&=\sum_{l=1}^{r}V^*(b'_{M'_l})+\sum_{i=2}^{k}V^*(b_i)\\
&=V^*(b'_{M_1\setminus K'})+\sum_{i=2}^{k}V^*(b_i).
\end{align*}
Taking the expectation over the outcomes of $a$ gives the first claim. The second claim follows from $V^*(b)=\sum_i V^*(b_i)$ and $V^*(b_1)\leq V^*(b)$.
\end{proof}

\section{The Heuristic and its Admissibility}
\label{app:heuristic}

For a belief $b=\langle K,U\rangle$ and a skill $j\notin K$, let $A_j(b)$ be the set of skills $s\in U$ with $j\in\mathord{\downarrow}s$ such that the query on $s$ is not removed in $b$. For each such $s$, we use $\hat{p}_{\mathrm{c},s}=\hat{p}_s\,\hat{\iota}_s$ to denote the optimistic probability of a correct answer, and
\begin{equation}
\kappa_{s,j}=\hat{p}_s\,\gamma\,c_j+(1-\hat{p}_s)\,\beta/|\mathord{\downarrow}s|
\label{eq:share}
\end{equation}
to denote the share of the expected cost of the query that is assigned to $j$. For a set $A$ of such skills, let $v_j(A)$ be the minimum expected cost of confirming $j$ when each query in $A$ can be asked at most once, a query on $s$ costs $\kappa_{s,j}$ and confirms $j$ with probability $\hat{p}_{\mathrm{c},s}$, and $j$ can be demonstrated at a cost of $\alpha\,c_j$, i.e.,
\begin{equation}
v_j(A)=\min\Big\{\alpha\,c_j,\;\min_{s\in A}\big[\kappa_{s,j}+(1-\hat{p}_{\mathrm{c},s})\,v_j(A\setminus\{s\})\big]\Big\}.
\label{eq:relaxed}
\end{equation}
The heuristic is $h(b)=\sum_{j\notin K}h_j(b)$ with $h_j(b)=v_j(A_j(b))$. We note that $v_j(A)\leq v_j(A')$ whenever $A'\subseteq A$. To compute $v_j(A)$, \name{} sets $v\leftarrow\alpha\,c_j$ and then, for each $s\in A$ in the decreasing order of $\kappa_{s,j}/\hat{p}_{\mathrm{c},s}$, sets $v\leftarrow\min\{v,\kappa_{s,j}+(1-\hat{p}_{\mathrm{c},s})\,v\}$. This is exact, as exchanging two consecutive queries $s$ and $s'$ in a sequence changes its expected cost by a positive multiple of $\hat{p}_{\mathrm{c},s'}\kappa_{s,j}-\hat{p}_{\mathrm{c},s}\kappa_{s',j}$, so an optimal sequence asks its queries in the increasing order of this ratio.

\begin{restated}{Proposition}{prop:admissible}
The heuristic $h$ is admissible for $\mathcal{M}_{b,w}$, i.e., $h(b')\leq V^*(b')$ for every state $b'$ of $\mathcal{M}_{b,w}$.
\end{restated}

\begin{proof}
We show that $h(b)\leq Q(b,a)$ for every belief $b=\langle K,U\rangle$ with $K\neq\mathcal{S}$ and every action $a$ that is a demonstration or a query that is not removed in $b$, assuming that $h(b')\leq V^*(b')$ for every outcome $b'$ of $a$. The result then follows by induction on $n(b)$ using Lemma~\ref{lem:pruning}, as $h(b)=0$ when $K=\mathcal{S}$. We use the fact that $A_j(b')\subseteq A_j(b)$ for every belief $b'$ that is reachable from $b$ and every $j\notin K'$, so that $h_j(b')\geq h_j(b)$.

If $a=\textsc{Demo}(t)$, its cost is $\sum_{j\in\mathrm{miss}_b(t)}\alpha\,c_j\geq\sum_{j\in\mathrm{miss}_b(t)}h_j(b)$, and $h_j(b')\geq h_j(b)$ for all the remaining skills, so $Q(b,a)\geq h(b)$.

If $a=\textsc{Query}(s)$, let $P=p_{\mathrm{k}}(s,b)$, $\iota=\iota(\mathrm{miss}_b(s))$, and $m=|\mathrm{miss}_b(s)|$. The expected cost of $a$ is $\sum_{j\in\mathrm{miss}_b(s)}\big[P\,\gamma\,c_j+(1-P)\,\beta/m\big]$. A skill $j\notin K$ that is not in $\mathrm{miss}_b(s)$ remains unknown in both the outcomes, where $h_j$ is at least $h_j(b)$. A skill $j\in\mathrm{miss}_b(s)$ becomes known with probability $P\,\iota$, and otherwise $h_j(b^-)\geq v_j(A_j(b)\setminus\{s\})$. Let $v=v_j(A_j(b)\setminus\{s\})$. Since $m\leq|\mathord{\downarrow}s|$ and $\iota\leq\hat{\iota}_s$, the contribution of $j$ to $Q(b,a)$ is at least
\[
x(P)=P\,\gamma\,c_j+(1-P)\,\beta/|\mathord{\downarrow}s|+(1-P\,\hat{\iota}_s)\,v.
\]
This is an affine function of $P$, and $0\leq P\leq\hat{p}_s$, so $x(P)\geq\min\{x(0),x(\hat{p}_s)\}$. We have $x(0)\geq v\geq h_j(b)$, and $x(\hat{p}_s)=\kappa_{s,j}+(1-\hat{p}_{\mathrm{c},s})\,v\geq h_j(b)$ by Eq.~\ref{eq:relaxed}, as $s\in A_j(b)$. Summing over all $j\notin K$ gives $Q(b,a)\geq h(b)$.
\end{proof}

\medskip
The same argument shows that $h$ is consistent, i.e., $h(b)\leq C(b,a)+\sum_{b'}T(b'\mid b,a)\,h(b')$ for every such action $a$.

\paragraph{Stopping rule.} During the search, LAO* maintains a lower bound $L(b)\leq V^*(b)$ for every belief that it has generated, initialized to $h(b)$. Let $J$ be the expected cost of the policy that follows the current best actions from the initial belief $b$ and demonstrates all the remaining skills at every belief $b_t$ that is not yet expanded, at a cost of $\alpha\,c(\mathcal{S}\setminus K_t)$. As $\mathcal{M}_{b,w}$ is acyclic, one backward pass over the expanded beliefs makes $L$ satisfy the Bellman equation at each of them, with the current best action attaining the minimum. Since $J$ and $L$ thus satisfy the same recursion at the expanded beliefs, $J-L(b)=\sum_t\rho_t\,\big(\alpha\,c(\mathcal{S}\setminus K_t)-L(b_t)\big)$, where $\rho_t$ is the probability of reaching $b_t$ under this policy. \name{} stops when this sum is at most $\varepsilon\,L(b)$. The policy starts with the current best action $a$ of $b$, so $Q(b,a)\leq J\leq(1+\varepsilon)\,L(b)\leq(1+\varepsilon)\,V^*(b)$.

\begin{figure}[!t]
\centering
\resizebox{\columnwidth}{!}{\input{Figures/knot_tying_tikz}}\\[2mm]
\resizebox{\columnwidth}{!}{\input{Figures/omniglot_tikz}}\\[2mm]
\resizebox{\columnwidth}{!}{\definecolor{kframe}{HTML}{007A5A}\definecolor{kfill}{HTML}{E0EFEB}%
\definecolor{uframe}{HTML}{9A6A00}\definecolor{ufill}{HTML}{F3EDE0}%
\definecolor{nframe}{HTML}{D55E00}\definecolor{nfill}{HTML}{F8EAE0}%
\definecolor{tframe}{HTML}{0072B2}\definecolor{tfill}{HTML}{F5F9FC}%
\definecolor{lframe}{HTML}{B0457F}\definecolor{lfill}{HTML}{F6E9F0}%
\definecolor{sframe}{HTML}{6B7280}%
\definecolor{lvA}{HTML}{374151}%
\definecolor{lvB}{HTML}{AEB6C2}%
\definecolor{lvC}{HTML}{E6E8EC}%
\definecolor{band}{HTML}{F6F7F8}
\definecolor{arrowc}{HTML}{2B2B2B}\definecolor{notec}{HTML}{555555}
\def\ovck{\tikz[baseline=0pt,solid]\draw[line width=0.8pt,line cap=round,line join=round](0,0.08)--(0.065,0)--(0.185,0.185);}%
\begin{tikzpicture}[
  font=\sffamily\small,
  >={Stealth[length=2mm]},
  skill/.style={draw=lvA, rounded corners=3pt, align=center, inner sep=3pt, minimum height=9mm, line width=0.6pt},
  task/.style={skill, fill=lvA, text=white, font=\sffamily\small\bfseries},
  man/.style={skill, fill=lvB},
  ges/.style={skill, fill=lvC, minimum width=20mm, inner sep=1.5pt, font=\sffamily\footnotesize},
  edge/.style={-{Stealth[length=1.8mm]}, line width=0.55pt, arrowc!80},
  medge/.style={-{Stealth[length=1.2mm]}, line width=0.4pt, arrowc!70},
  flow/.style={->, line width=1.1pt, arrowc},
  panel/.style={draw, rounded corners=4pt, line width=0.7pt},
  lab/.style={font=\sffamily\footnotesize, align=left},
  head/.style={font=\sffamily\small\bfseries, anchor=west},
  lvl/.style={font=\sffamily\footnotesize\bfseries, rotate=90, anchor=center},
  stepn/.style={circle, fill=arrowc, text=white, inner sep=0pt, minimum size=4mm, font=\sffamily\scriptsize\bfseries},
  mini/.style={circle, draw, inner sep=0pt, minimum size=4.7mm, line width=0.6pt, font=\sffamily\scriptsize\bfseries},
  mk/.style={mini, draw=kframe, fill=kfill, text=kframe},
  mu/.style={mini, draw=uframe, fill=ufill, text=uframe, dashed},
  mn/.style={mini, draw=nframe, fill=nfill, text=nframe, densely dotted, line width=0.8pt},
  lk/.style={mini, draw=lframe, fill=lframe},
  ln/.style={mini, draw=lframe, fill=white},
]

\node[head] at (-1.6,5.25) {(c) Taking an image with a satellite (HTN, Satellite)};
\draw[panel, draw=sframe, fill=white] (-1.6,-1.85) rectangle (12.8,4.95);
\fill[band, rounded corners=3pt] (-1.45,3.85) rectangle (12.65,4.8);
\fill[band, rounded corners=3pt] (-1.45,2.5) rectangle (12.65,3.5);
\fill[band, rounded corners=3pt] (-1.45,0.3) rectangle (12.65,2.15);
\fill[band, rounded corners=3pt] (-1.45,-1.7) rectangle (12.65,-0.05);
\node[lvl, text=lvA] at (-1.12,4.325) {Task};
\node[lvl, text=lvA] at (-1.12,3.0) {Methods};
\node[lvl, text=lvA] at (-1.12,1.225) {Subtasks};
\node[lvl, text=lvA] at (-1.12,-0.875) {Actions};
\draw[edge] (8.3,4.5) -- (9.05,4.5);
\node[lab, anchor=west, text=notec] at (9.1,4.5) {points from a skill to\\a prerequisite of it};
\node[task] (t) at (5.6,4.325) {Do observation};
\node[man] (m0) at (3.2,3.0) {Method 1};
\node[man] (m1) at (9.2,3.0) {Method 2};
\node[ges] (ai) at (1.3,1.65) {Activate\\instrument};
\node[ges] (ac) at (4.3,0.85) {Auto-calibrate};
\node[ges] (so) at (0.2,-0.875) {Switch on};
\node[ges] (ca) at (3.4,-0.875) {Calibrate};
\node[ges] (tt) at (7.0,-0.875) {Turn to};
\node[ges] (ti) at (10.6,-0.875) {Take image};
\draw[edge] (t) -- (m0); \draw[edge] (t) -- (m1);
\draw[edge] (m0) -- (ai.north); \draw[edge] (m0) -- (tt.north); \draw[edge] (m0) -- (ti.north);
\draw[edge] (m1) -- (tt.north); \draw[edge] (m1) -- (ti.north);
\draw[edge] (ai) -- (so.north); \draw[edge] (ai) -- (ac);
\draw[edge] (ac) -- (ca.north); \draw[edge] (ac) -- (tt.north);
\end{tikzpicture}%
}
\caption{Examples of the hierarchies used in the evaluation. (a) A part of a JIGSAWS hierarchy for knot tying, with motion primitives omitted. The image below each gesture is a frame from the JIGSAWS videos~\cite{gao2014jigsaws}. (b) An Omniglot hierarchy for writing a sentence of three words using six Latin characters~\cite{lake2015human}. Each character has the stroke primitives that it is drawn with as its prerequisites, and a dot marks the start of a stroke. (c) The hierarchy of an HTN problem from the Satellite domain~\cite{holler2020hddl}, where the two methods of the task are skills, and the action \emph{Turn to} is a prerequisite of three skills.}
\label{fig:hierarchies}
\end{figure}

\section{Confusion Model}
\label{app:confusion}

This section defines the set $I$ of a learner $\langle K^*,I\rangle$ and the probability $\iota(A)$ used in Sec.~\ref{sec:approach}. A learner can confuse two skills that are at the same level of the hierarchy, i.e., perform one of them when asked for the other. We model this using a random exchange of the names of the skills. For each level of the hierarchy, except for the two lowest levels, we consider every pair of skills at that level in a fixed order, and exchange the names of the two skills with a probability $\rho$. As the exchanges are applied one after the other, a later exchange can undo an earlier one, and the result is a random permutation of the names at each level. We say that a skill $s$ is \emph{intact} if the skill that carries the name of $s$ after the exchanges has the same prerequisites as $s$, and it performs a skill $s$ that it has learned incorrectly if some skill in $\mathord{\downarrow}s$ is not intact. The set $I$ consists of these skills, which are not in $K^*$. The skills at the two lowest levels are always intact.

Hence, a learner answers a query on $s$ correctly if it has learned $s$ and every skill in $\mathord{\downarrow}s$ is intact, it gives an incorrect answer if it has learned $s$ and some skill in $\mathord{\downarrow}s$ is not intact, and it answers that it does not know $s$ otherwise. For a set of skills $A$, $\iota(A)$ is the probability that every skill in $A$ is intact. The exchanges at different levels are independent, so $\iota(A)$ is the product, over the levels, of the probability that all the skills of $A$ at that level are intact. \name{} computes these probabilities exactly by enumerating the permutations of a level that has at most eight skills, and estimates them using 20,000 samples for larger levels. As $\iota(A)$ is the probability of an event that requires every skill in $A$ to be intact, $\iota(A)\leq\iota(A')$ whenever $A'\subseteq A$, which is the property used in App.~\ref{app:proofs}. The same samples are used for all the sets $A$ of a level, so the estimates also satisfy this property. We use $\rho=0.8$ for the simulated learners and for \name{} in all the experiments.

\section{Exact Answer Probabilities}
\label{app:exact}

This section gives the exact probabilities of the answers under the learner model of Sec.~\ref{sec:approach}, which Eq.~\ref{eq:answers} approximates. We consider a learner whose knowledge state is drawn once before teaching, and for whom a demonstration of $s$ adds only the skills in $\mathord{\downarrow}s$. The prediction $p_{\mathrm{k}}=\prod_{j\in\mathrm{miss}_b(s)}f(E,q_j)$ of Sec.~\ref{sec:approach} differs from the exact probability in three cases. (i) After a don't-know answer on $s$, a query on a prerequisite of $s$ is predicted as if this answer was not observed. E.g., let $a$ be the only prerequisite of $s$, and let both be known with probability $p$. After a don't-know answer on $s$, the prediction for $a$ is $p$, whereas the exact probability is $p/(1+p)$. (ii) A prerequisite that was demonstrated before it was confirmed by an answer is treated as if the learner knew it beforehand. E.g., if $a$ is demonstrated and $s$ is then queried, the prediction is $f(E,q_s)$, whereas the exact probability is $f(E,q_a)\,f(E,q_s)$, as a learner who did not know $a$ cannot have known $s$. (iii) An incorrect answer on $s$ shows that the learner has learned every skill in $\mathord{\downarrow}s$, whereas the belief update only removes $s$ from $U$.

\paragraph{Exact probabilities.} We fix an expertise $E$ and use $f_j=f(E,q_j)$. The knowledge curve of Sec.~\ref{sec:approach} is equivalent to drawing an independent variable $X_j$ for each skill $j$, with $X_j=1$ with probability $f_j$ and $X_j=0$ otherwise, such that the learner has learned a skill $s$ iff $X_j=1$ for every $j\in\mathord{\downarrow}s$. A query is asked only on a skill that has not been demonstrated, so its answer is don't know iff the learner had not learned the skill before teaching. Let $h$ be a sequence of actions and answers, let $K^{+}$ be the union of the sets $\mathord{\downarrow}s$ over the queries in $h$ that were answered correctly or incorrectly, let $s_1,\ldots,s_r$ be the queries in $h$ that were answered with don't know, and let $D_i=\mathord{\downarrow}s_i\setminus K^{+}$. For a collection $\mathcal{D}$ of sets of skills, let
\begin{equation}
\nu_E(\mathcal{D})=\sum_{\mathcal{T}\subseteq\mathcal{D}}(-1)^{|\mathcal{T}|}\prod_{j\in\bigcup\mathcal{T}}f_j,
\label{eq:nu}
\end{equation}
which is the probability that no set in $\mathcal{D}$ has $X_j=1$ for all of its skills. It is $0$ if $\mathcal{D}$ contains the empty set.

\begin{proposition}
\label{prop:exact}
Let $\mathcal{D}_h=\{D_1,\ldots,D_r\}$. Under the learner model of Sec.~\ref{sec:approach}, (i) the probability of the answers in $h$ for an expertise $E$ is proportional to $L_h(E)=\prod_{j\in K^{+}}f_j\;\nu_E(\mathcal{D}_h)$ with a factor that does not depend on $E$, so the posterior over the expertise is $w_h(E)\propto w_0(E)\,L_h(E)$ for an initial distribution $w_0$; and (ii) for a skill $s$ that has not been demonstrated, with $G=\mathord{\downarrow}s\setminus K^{+}$, the probability that the answer to a query on $s$ is correct or incorrect is
\begin{equation}
p_{\mathrm{k}}(E;s,h)=\prod_{j\in G}f_j\;\frac{\nu_E\big(\{D_i\setminus G\}_{i=1}^{r}\big)}{\nu_E(\mathcal{D}_h)}.
\label{eq:exactpk}
\end{equation}
\end{proposition}

\begin{proof}
Let $B_s$ be the event that $X_j=1$ for every $j\in\mathord{\downarrow}s$. A query on $s$ receives a correct or an incorrect answer iff $B_s$ holds, and which of the two it receives depends only on the confusion of the learner, which is independent of $E$ and of the variables $X_j$. Hence, up to a factor that does not depend on $E$, the probability of the answers in $h$ is the probability that $X_j=1$ for every $j\in K^{+}$ and that no $B_{s_i}$ holds. When $X_j=1$ for every $j\in K^{+}$, the event $B_{s_i}$ holds iff $X_j=1$ for every $j\in D_i$. We use $A_i$ to denote this event. As the variables are independent and the sets $D_i$ are disjoint from $K^{+}$, the probability of the answers is $\prod_{j\in K^{+}}f_j$ times the probability that no $A_i$ holds, which is $\sum_{\mathcal{T}}(-1)^{|\mathcal{T}|}\Pr[\bigcap_{i\in\mathcal{T}}A_i]=\nu_E(\mathcal{D}_h)$ by inclusion--exclusion. This shows (i). For (ii), $B_s$ holds together with the answers in $h$ iff $X_j=1$ for every $j\in K^{+}\cup G$ and, for each $i$, some $j\in D_i\setminus G$ has $X_j=0$. The probability of this event is $\prod_{j\in K^{+}\cup G}f_j\;\nu_E(\{D_i\setminus G\}_{i=1}^{r})$, and dividing it by the probability of the answers in $h$ gives Eq.~\ref{eq:exactpk}.
\end{proof}

\medskip
The probabilities of the three answers are then obtained from $p_{\mathrm{k}}(E;s,h)$ as in Eq.~\ref{eq:answers}. Eq.~\ref{eq:exactpk} is the same as the product in Sec.~\ref{sec:approach} when no query was answered with don't know and no skill was demonstrated before it was confirmed. It is $0$ when $D_i\subseteq G$ for some $i$, i.e., when a query on $s$ or on one of its prerequisites was answered with don't know. A set $D_i$ that contains another set $D_{i'}$ can be dropped from $\mathcal{D}_h$ as it does not change $\nu_E$, and $\nu_E$ is a product over the groups of sets that share no skills, so the sum in Eq.~\ref{eq:nu} is needed only within such a group. Moreover, a don't-know answer can only lower the probability of $B_s$~\cite{harris1960lower}, so $p_{\mathrm{k}}(E;s,h)\leq\prod_{j\in G}f_j\leq f_s$, and the optimistic probability $\hat{p}_s$ of App.~\ref{app:proofs} remains an upper bound. We leave the use of these probabilities in \name{} to future work, as it requires the belief to record $K^{+}$ and the sets $D_i$, and the results of App.~\ref{app:proofs} and App.~\ref{app:heuristic} to be extended to them.

\section{Knowledge Curves of the Learners}
\label{app:curves}

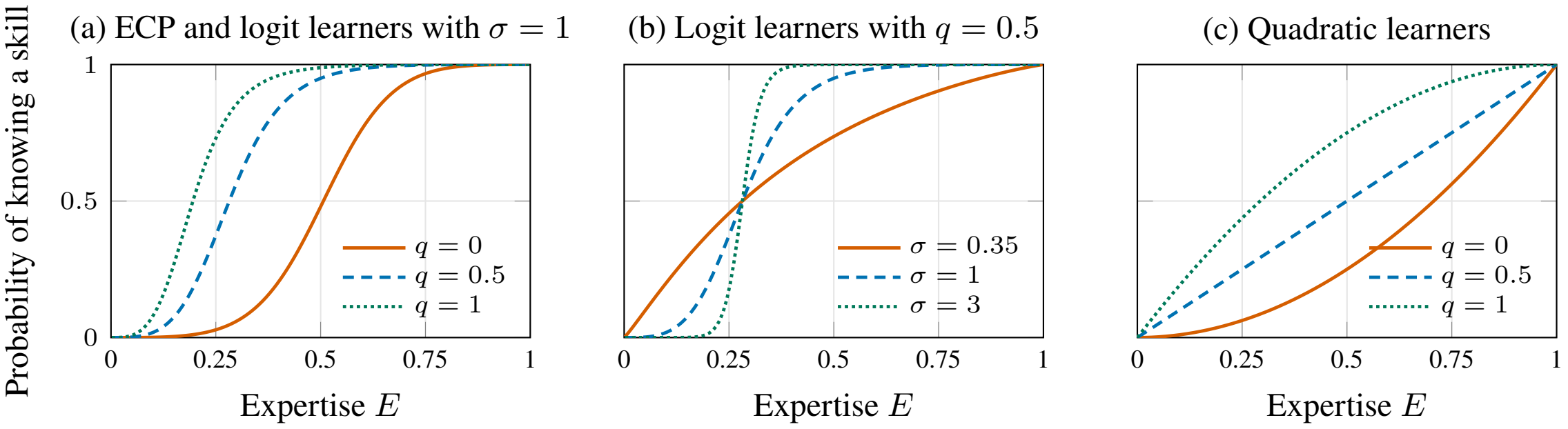
\begin{figure*}[t]
\centering
\begin{tikzpicture}
\begin{axis}[name=ca, width=5.6cm, height=4.2cm, xmin=0, xmax=1, ymin=0, ymax=1, xtick={0,0.25,0.5,0.75,1}, xticklabels={0,0.25,0.5,0.75,1}, ytick={0,0.5,1}, xlabel={Expertise $E$}, tick label style={font=\scriptsize}, label style={font=\footnotesize}, title style={font=\footnotesize, yshift=-1.5mm}, grid=major, grid style={black!10}, legend pos=south east, legend style={font=\scriptsize, draw=none, fill=none, row sep=-2pt, inner sep=1pt}, legend cell align=left, ylabel={Probability of knowing a skill}, title={(a) \name{} and logit learners with $\sigma=1$}]
\addplot[ecporange, line width=0.9pt, domain=0.002:0.998, samples=120] {1/(1+exp(pi*1*(ln((1-x)/x)+0.0264)))}; \addlegendentry{$q=0$}
\addplot[ecpblue, line width=0.9pt, densely dashed, domain=0.002:0.998, samples=120] {1/(1+exp(pi*1*(ln((1-x)/x)-0.934)))}; \addlegendentry{$q=0.5$}
\addplot[ecpgreen, line width=0.9pt, densely dotted, domain=0.002:0.998, samples=120] {1/(1+exp(pi*1*(ln((1-x)/x)-1.415)))}; \addlegendentry{$q=1$}
\end{axis}
\begin{axis}[name=cb, at={(ca.east)}, anchor=west, xshift=9mm, width=5.6cm, height=4.2cm, xmin=0, xmax=1, ymin=0, ymax=1, xtick={0,0.25,0.5,0.75,1}, xticklabels={0,0.25,0.5,0.75,1}, ytick={0,0.5,1}, xlabel={Expertise $E$}, tick label style={font=\scriptsize}, label style={font=\footnotesize}, title style={font=\footnotesize, yshift=-1.5mm}, grid=major, grid style={black!10}, legend pos=south east, legend style={font=\scriptsize, draw=none, fill=none, row sep=-2pt, inner sep=1pt}, legend cell align=left, yticklabels={}, title={(b) Logit learners with $q=0.5$}]
\addplot[ecporange, line width=0.9pt, domain=0.002:0.998, samples=120] {1/(1+exp(pi*0.35*(ln((1-x)/x)-0.934)))}; \addlegendentry{$\sigma=0.35$}
\addplot[ecpblue, line width=0.9pt, densely dashed, domain=0.002:0.998, samples=120] {1/(1+exp(pi*1*(ln((1-x)/x)-0.934)))}; \addlegendentry{$\sigma=1$}
\addplot[ecpgreen, line width=0.9pt, densely dotted, domain=0.002:0.998, samples=120] {1/(1+exp(pi*3*(ln((1-x)/x)-0.934)))}; \addlegendentry{$\sigma=3$}
\end{axis}
\begin{axis}[at={(cb.east)}, anchor=west, xshift=9mm, width=5.6cm, height=4.2cm, xmin=0, xmax=1, ymin=0, ymax=1, xtick={0,0.25,0.5,0.75,1}, xticklabels={0,0.25,0.5,0.75,1}, ytick={0,0.5,1}, xlabel={Expertise $E$}, tick label style={font=\scriptsize}, label style={font=\footnotesize}, title style={font=\footnotesize, yshift=-1.5mm}, grid=major, grid style={black!10}, legend pos=south east, legend style={font=\scriptsize, draw=none, fill=none, row sep=-2pt, inner sep=1pt}, legend cell align=left, yticklabels={}, title={(c) Quadratic learners}]
\addplot[ecporange, line width=0.9pt, domain=0:1, samples=60] {x^2}; \addlegendentry{$q=0$}
\addplot[ecpblue, line width=0.9pt, densely dashed, domain=0:1, samples=2] {x}; \addlegendentry{$q=0.5$}
\addplot[ecpgreen, line width=0.9pt, densely dotted, domain=0:1, samples=60] {2*x-x^2}; \addlegendentry{$q=1$}
\end{axis}
\end{tikzpicture}
\caption{Probability that a learner with expertise $E$ knows a skill of ease $q$ when it knows all the prerequisites of the skill. (a) The knowledge curve of Eq.~\ref{eq:curve}, which \name{} uses, and which a logit learner with a steepness of $\sigma=1$ follows. (b) The curves of logit learners with different values of the steepness $\sigma$. (c) The curve of the quadratic learners.}
\label{fig:curves}
\end{figure*}

This section describes the knowledge curves that are used to generate the simulated learners, and how they differ from the curve that \name{} uses to predict the answers of a learner (Fig.~\ref{fig:curves}). In each case, a curve gives the probability that a learner with expertise $E$ knows a skill of ease $q$ when it knows all the prerequisites of the skill.

\paragraph{The curve used by \name{}.} The curve in Eq.~\ref{eq:curve} is S-shaped, with $f(0,q)=0$, $f(1,q)=1$, and $f(m(q),q)=\frac{1}{2}$ (Fig.~\ref{fig:curves}(a)). The expertise $m(q)$ at which a learner knows a skill with probability $\frac{1}{2}$ decreases from 0.51 for the hardest skills, which have $q=0$, to 0.20 for the easiest skills, which have $q=1$. Hence, a learner with $E=0.1$ is unlikely to know any skill, and a learner with $E=0.9$ is likely to know every skill whose prerequisites it knows.

\paragraph{Logit learners.} A logit learner uses the same curve with its right-hand side multiplied by a steepness $\sigma$, i.e., $\mathrm{logit}\,f_{\sigma}(E,q)=\sigma\,\kappa\,(\mathrm{logit}\,E-\mathrm{logit}\,m(q))$. The steepness is drawn for each learner from $[0.35,3]$ such that $\ln\sigma$ is uniformly distributed. It leaves $m(q)$ unchanged and changes how fast the probability increases around it (Fig.~\ref{fig:curves}(b)). For $\sigma<1$ the curve is flatter, so a learner with a low expertise knows more skills, and a learner with a high expertise knows fewer skills, than \name{} predicts. For $\sigma>1$ the curve is closer to a step at $m(q)$. \name{} fixes $\sigma=1$, so the logit learners follow its learner model only up to this steepness.

\paragraph{Quadratic learners.} A quadratic learner uses the curve $f(E,q)=E+(2q-1)\,E\,(1-E)$, which is $E^2$ for $q=0$, $E$ for $q=0.5$, and $2E-E^2$ for $q=1$ (Fig.~\ref{fig:curves}(c)). This curve is not S-shaped, and the expertise at which a learner knows a skill with probability $\frac{1}{2}$ decreases from 0.71 for $q=0$ to 0.29 for $q=1$. Hence, a quadratic learner with a high expertise knows fewer skills than Eq.~\ref{eq:curve} predicts, e.g., for $E=0.7$ and $q=0$ it knows a skill with probability 0.49, compared to 0.93. A quadratic learner with $E=0.1$ knows more skills than predicted, e.g., it knows a skill of ease $q=0.5$ with probability 0.10, compared to 0.02.

\paragraph{Uniform learners.} The knowledge state of a uniform learner is drawn approximately uniformly from all the sets of skills that are closed under prerequisites. It uses no knowledge curve, and hence it is independent of $E$ and of the ease of a skill.

\section{Hierarchies, Costs, and PPDDL Encoding}
\label{app:costs}

\begin{table}[t]
\centering\scriptsize\shadedtable
\setlength{\tabcolsep}{3.5pt}
\begin{tabular}{llccccc}
\toprule
Family & Domain & \# & $|\mathcal{S}|$ & Levels & Leaves & Shared \\
\midrule
HTN & Barman & 2 & 14--15 & 3 & 10 & 3--4 \\
\sh  & Blocksworld & 3 & 16--18 & 7--12 & 5 & 4--5 \\
 & Childsnack & 1 & 9 & 3 & 6 & 2 \\
\sh  & Depots & 2 & 18--19 & 8--9 & 6 & 9 \\
 & Gripper & 1 & 7 & 4 & 4 & 1 \\
\sh  & Hiking & 3 & 18--23 & 9--14 & 7 & 2--3 \\
 & Rover & 3 & 19--25 & 5 & 10--13 & 2--3 \\
\sh  & Satellite & 2 & 7--9 & 4--5 & 4 & 1--2 \\
JIGSAWS & Knot tying & 2 & 14--17 & 4 & 4--7 & 4--7 \\
\sh  & Needle passing & 2 & 17--21 & 4 & 5--9 & 3--6 \\
 & Suturing & 2 & 18--23 & 4 & 6--11 & 3--7 \\
\sh Omniglot & Greek & 1 & 15 & 4 & 5 & 6 \\
 & Korean & 1 & 18 & 4 & 8 & 4 \\
\sh  & Latin & 5 & 14--29 & 4 & 4--11 & 1--8 \\
Handwriting & ``is'' & 1 & 7 & 3 & 4 & 0 \\
\sh  & ``this'' & 1 & 12 & 4 & 5 & 4 \\
 & ``this that'' & 1 & 19 & 4 & 8 & 8 \\
\sh LabDex & Hot NaCl solution & 1 & 22 & 4 & 13 & 3 \\
 & Hot water and mixture & 1 & 31 & 4 & 19 & 1 \\
\sh  & Mixed NaCl solution & 1 & 25 & 4 & 16 & 3 \\
 & Weighed mixture & 1 & 18 & 4 & 10 & 2 \\
\bottomrule
\end{tabular}
\caption{The 37 hierarchies used in the evaluation. For each domain, the columns show the number of hierarchies, and the ranges of the number of skills, the number of levels, the number of skills without prerequisites, and the number of skills that are prerequisites of more than one skill.}
\label{tab:allhier}
\end{table}

\paragraph{Hierarchies.} Table~\ref{tab:allhier} lists the hierarchies of each family. The HTN hierarchies come from 17 problems of eight domains, and a problem of the same domain can lead to a hierarchy with a different number of levels, as the methods that decompose its task are different. We build an HTN hierarchy from the task network of a problem. The goal tasks of the problem are the top skills, and a primitive action is a skill without prerequisites. A compound task with one method has the subtasks of that method as its prerequisites, and a compound task with several methods has each method as a prerequisite, which in turn has its subtasks as prerequisites. Tasks and actions are lifted, i.e., their parameters are dropped, so a task that occurs several times, such as picking up each of the two balls in Gripper, is a single skill that can be used several times by the same skill. A recursive task, such as clearing a block in Blocksworld, is unrolled to the depth that the problem needs, and each level of the recursion is a separate skill. The JIGSAWS hierarchies consist of two hierarchies for each of the three surgical tasks of the dataset, the Omniglot hierarchies use characters from the Greek, Korean, and Latin alphabets, the Handwriting hierarchies decompose the three phrases shown in the table, and the LabDex hierarchies decompose four laboratory tasks. Fig.~\ref{fig:hierarchies} shows a JIGSAWS hierarchy, an Omniglot hierarchy, and an HTN hierarchy, in addition to a LabDex hierarchy in Fig.~\ref{fig:overview}(a). In all four, several skills are prerequisites of more than one skill, e.g., the first stroke primitive in Fig.~\ref{fig:hierarchies}(b) is a prerequisite of four characters.

\paragraph{Costs.} The cost $c_s$ of each skill is a part of the hierarchy. In the Omniglot hierarchies, a stroke primitive has a cost of 5, or of 10 if the stroke turns by more than $\pi$ in total, and every other skill has a cost of 5 for each of its prerequisites, where a prerequisite that is used twice is counted twice. The JIGSAWS hierarchies use the same costs, where a motion primitive takes the place of a stroke primitive. In the HTN hierarchies, an action has a cost of 5, a method without subtasks has a cost of 1, and every other skill has a cost of 5 for each of its prerequisites. In the LabDex hierarchies, the costs are 5, 10, 15, and 20 for a robot action, a step, a procedure, and the task, respectively. A demonstration of $s$ in a belief $b$ costs $\alpha\cdot c(\mathrm{miss}_b(s))$, so the cost of teaching a skill includes the costs of the prerequisites that the learner is not yet known to know.

\paragraph{PPDDL encoding.} $\mathcal{M}_{b,w}$ can be written in PPDDL~\cite{younes2004ppddl} using two propositions for each skill $s$: one that holds iff $s\in K$, and one that holds iff $s\in U$. The initial state encodes $b$, and the goal requires the first proposition to hold for every skill. A demonstration of $s$ is applicable if $s\notin K$, and it adds every skill in $\mathord{\downarrow}s$ to $K$ and removes it from $U$. Its cost is encoded using one conditional effect for each skill $j\in\mathord{\downarrow}s$, which decreases the reward by $\alpha c_j$ if $j\notin K$. A query on $s$ is applicable if $s\in U$, and it has a probabilistic effect with three outcomes. The first outcome has the same effect on $K$ and $U$ as a demonstration, and the other two remove $s$ from $U$. The probabilities and the costs of these outcomes depend on $\mathrm{miss}_b(s)$, and we write them for the belief $b$ in which the problem is generated. Hence, the encoding is exact for the next action, and a new problem is generated after every answer, in the same way as \name{} builds a new SSP in each iteration of Alg.~\ref{alg:ecp}.

\section{Extended Related Work}
\label{app:related}

This section discusses the related work that is not covered in the main paper.

\paragraph{Decision-theoretic tutoring.} \citet{murray2004looking} select tutorial actions by looking ahead in a dynamic decision network, \citet{folsom2013tractable} present compact POMDP representations for tutoring, and \citet{ramachandran2019personalized} use a POMDP to decide the kind of help that a robot tutor gives. Multi-armed bandits select exercises using the observed progress of a learner~\cite{clement2015multi}, and \citet{kaser2016stop} learn when to stop practicing a skill. These approaches decide how to tutor a learner on a given skill, whereas \name{} decides which skills to demonstrate and which to query.

\paragraph{Machine teaching and curriculum learning.} Machine teaching selects the examples that lead a learner to a target model~\cite{zhu2015machine}. It has been extended to human learners~\cite{singla2014near}, including ones who learn several concepts~\cite{hunziker2019teaching}, and to learners whose parameters are unknown to the teacher, who then interacts with the learner while teaching~\cite{melo2018interactive}. Curriculum learning orders the training examples~\cite{bengio2009curriculum} or the training tasks~\cite{narvekar2020curriculum} for a machine learner. Unlike our approach, these approaches do not use prerequisites among skills, and in curriculum learning the teacher can observe the state of the learner.

\paragraph{Learner models with prerequisites.} Cognitive diagnostic adaptive testing~\cite{cheng2009cognitive} selects the questions that identify which of a set of attributes a learner has mastered, and \citet{guzman2007adaptive} apply item response theory to a tree of concepts related by aggregation, without prerequisites. Recent knowledge tracing approaches use prerequisites as constraints on the predicted answers~\cite{chen2018prerequisite} or as a graph over which a neural network operates~\cite{nakagawa2019graph}. These approaches estimate the knowledge of a learner using data from past learners, and they do not plan what to teach.

\paragraph{Demonstrations, queries, and skill hierarchies.} In learning from demonstration~\cite{argall2009survey}, a robot learns a skill from the demonstrations of a teacher. Robot learners can reduce the number of demonstrations that they need by asking questions~\cite{cakmak2012designing} or by requesting demonstrations only where their current policy fails~\cite{mu2024adademo}. These approaches address the same trade-off as ours with the robot as the learner. For human learners, \citet{mariani2021skill} adapt training curricula for robot-assisted surgery using the performance of a trainee, and \citet{ghonasgi2021capturing} formulate human skill acquisition as a curriculum MDP with a hidden skill state. Skill hierarchies originate in the learning hierarchies of \citet{gagne1968learning}. Hierarchical task networks~\cite{erol1994htn,holler2020hddl} have been used as the expert model of a tutor~\cite{siddiqui2024htn}, and they can be constructed automatically~\cite{hayes2016autonomously}, which is complementary to our approach as it assumes that the hierarchy is given.

\paragraph{Testing with precedence constraints and the value of information.} \citet{wei2013sequential} study sequential testing when the tests have precedence constraints, and adaptive submodularity~\cite{golovin2011adaptive} provides approximation guarantees for greedy policies in active learning and stochastic optimization. These settings do not include an action that corresponds to a demonstration. Our rule for pruning a query compares its expected cost with its expected saving, which is an instance of the value of information~\cite{howard1966information} and is similar to the thresholds used to decide between testing and treating a patient~\cite{pauker1980threshold}.

\paragraph{Probabilistic planning.} Labeled RTDP~\cite{bonet2003labeled} and bounded RTDP~\cite{mcmahan2005bounded} are trial-based alternatives to LAO*, and Monte Carlo tree search~\cite{kocsis2006bandit,silver2010pomcp} samples large state and belief spaces. \citet{mausam2012planning} present a comprehensive overview of these methods. For acyclic problems such as ours, \citet{bonet2012action} compare AO* with Monte Carlo tree search. Domain-independent admissible heuristics for SSPs~\cite{trevizan2017occupation} could replace our heuristic, and the decomposition of an MDP into weakly coupled sub-problems~\cite{meuleau1998solving}, like factored planning for deterministic domains~\cite{amir2003factored}, generalizes our setting, where the components are fully independent and the decomposition is exact.

\section{Statistical Significance}
\label{app:significance}

Every method is evaluated on the same 100 learners for each hierarchy, so we compare two methods using the paired difference of their costs. Table~\ref{tab:significance} reports the reduction in the mean cost of \name{} relative to three other methods, along with a 95\% confidence interval. As the learners of a hierarchy are not independent, we compute the intervals using a bootstrap with 2000 samples that resamples the hierarchies and then the learners of each sampled hierarchy. An interval that excludes zero corresponds to a difference that is significant at the 5\% level.

\name{} has a lower mean cost than the best fixed curriculum on all 37 hierarchies for logit learners, and on 24 to 37 of them for quadratic and uniform learners. Its improvement over its Greedy version for logit learners holds on 25 to 30 of the hierarchies.

\section{Additional Results}
\label{app:results}

\paragraph{Planning without a time limit.} We ran \name{} and its Greedy version without a time limit on 15 logit learners per hierarchy with $\beta=10$, for all the hierarchies except the LabDex ones. The runs finished for 23 of these 33 hierarchies, and on these the Greedy version has a 2.6\% higher cost than \name{}. With the time limit of 1 second, the difference on the same learners is also 2.6\%, so the actions for which LAO* does not stop in time have little effect on the cost.

\paragraph{Cheap correct answers.} With $\gamma=1$ and $\beta=10$, the mean costs for logit learners are 1011 for Bottom-up, 991 for \name{}-Prior, 975 for \name{}, 966 for \name{}-True, and 914 for Oracle. Hence, \name{} closes 38\% of the gap, compared to 26\% for $\gamma=5$.

\begin{table}[t]
\centering\scriptsize\shadedtable
\setlength{\tabcolsep}{1.8pt}
\begin{tabular}{lccccccccccc}
\toprule
 & & & & \multicolumn{4}{c}{$\beta=10$} & \multicolumn{4}{c}{$\beta=25$} \\
\cmidrule(lr){5-8}\cmidrule(lr){9-12}
Family & Levels & \# & $|\mathcal{S}|$ & Depth & \name{} & Greedy & TL & Depth & \name{} & Greedy & TL \\
\midrule
LabDex & 4 & 4 & 18--31 & 17 & 19 & 13 & 24 & 17 & 25 & 21 & 24 \\
\sh  & 5 & 3 & 33--49 & 34 & 36 & 32 & 55 & 34 & 41 & 38 & 40 \\
 & 6 & 1 & 51 & 44 & 45 & 42 & 71 & 44 & 47 & 44 & 60 \\
\sh JIGSAWS & 4 & 3 & 14--18 & 20 & 22 & 17 & 20 & 21 & 26 & 23 & 19 \\
 & 5 & 2 & 33--50 & 37 & 38 & 36 & 47 & 40 & 42 & 41 & 40 \\
\sh  & 6 & 1 & 52 & 39 & 40 & 39 & 58 & 42 & 45 & 44 & 53 \\
Omniglot & 4 & 2 & 24--29 & 37 & 39 & 39 & 4 & 37 & 43 & 42 & 4 \\
\sh  & 5 & 2 & 25--30 & 37 & 40 & 38 & 29 & 39 & 43 & 42 & 41 \\
 & 6 & 1 & 56 & 39 & 41 & 41 & 76 & 42 & 44 & 44 & 100 \\
\sh Handwriting & 4 & 1 & 19 & 27 & 30 & 29 & 6 & 29 & 38 & 38 & 6 \\
 & 5 & 1 & 20 & 28 & 31 & 27 & 15 & 29 & 41 & 38 & 14 \\
\bottomrule
\end{tabular}
\caption{Gap closed (\%) by Depth, \name{}, and its Greedy version for logit learners on hierarchies with more levels. The rows with four levels show the hierarchies from which the deeper ones are built. TL is the percentage of the decisions of \name{} for which LAO* reaches the time limit of 1 second.}
\label{tab:scaling}
\end{table}

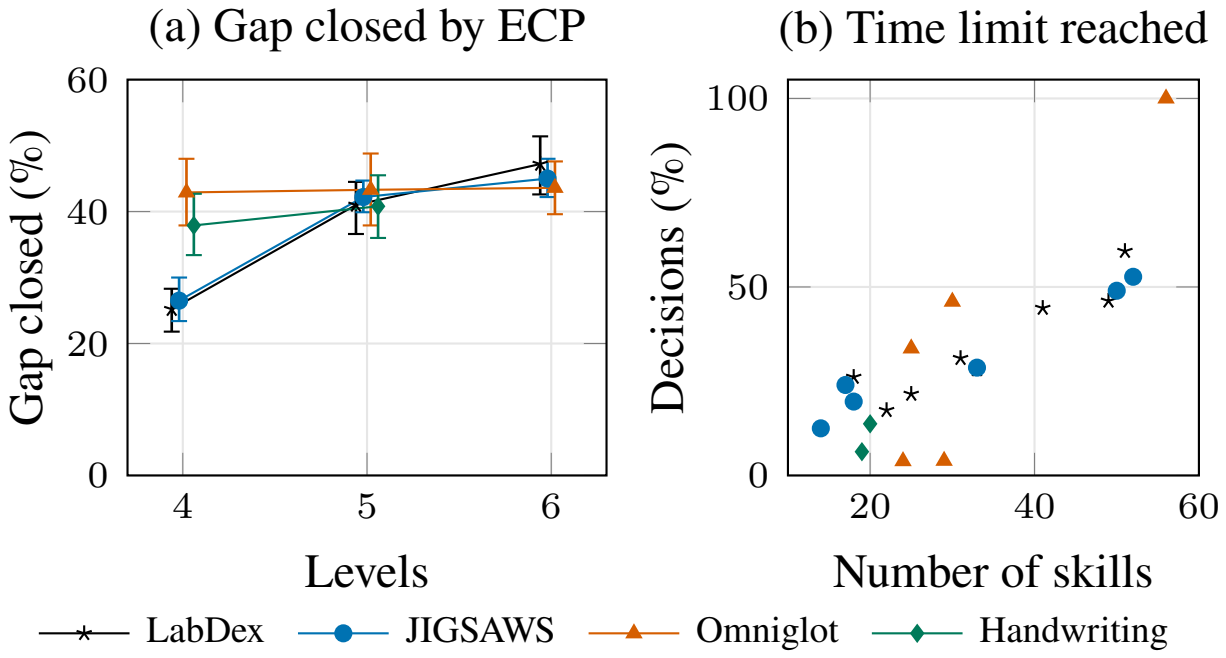
\begin{figure}[t]
\centering
\begin{tikzpicture}
\begin{axis}[name=lev, width=4.75cm, height=4.2cm, tick label style={font=\scriptsize}, label style={font=\footnotesize}, title style={font=\footnotesize, yshift=-1.5mm}, ylabel style={yshift=-1.5mm}, grid=major, grid style={black!10}, cycle list={}, xmin=3.7, xmax=6.3, ymin=0, ymax=60, xtick={4,5,6}, xlabel={Levels}, ylabel={Gap closed (\%)}, title={(a) Gap closed by \name{}}, legend to name=scaleleg, legend columns=4, legend style={font=\scriptsize, draw=none, column sep=1pt, /tikz/every even column/.append style={column sep=4pt}}]
\addplot+[black, mark=star, mark size=1.5pt, mark options={solid}, error bars/.cd, y dir=both, y explicit, error bar style={solid, line width=0.5pt}] coordinates {(3.94,25.2) -= (0,3.4) += (0,3.1) (4.94,41.0) -= (0,4.4) += (0,3.5) (5.94,47.2) -= (0,4.6) += (0,4.2)};
\addlegendentry{LabDex}
\addplot+[ecpblue, mark=*, mark size=1.5pt, mark options={solid}, error bars/.cd, y dir=both, y explicit, error bar style={solid, line width=0.5pt}] coordinates {(3.98,26.5) -= (0,3.1) += (0,3.5) (4.98,42.2) -= (0,2.3) += (0,2.5) (5.98,45.0) -= (0,2.8) += (0,3.0)};
\addlegendentry{JIGSAWS}
\addplot+[ecporange, mark=triangle*, mark size=1.5pt, mark options={solid}, error bars/.cd, y dir=both, y explicit, error bar style={solid, line width=0.5pt}] coordinates {(4.02,42.9) -= (0,5.0) += (0,5.1) (5.02,43.3) -= (0,5.4) += (0,5.5) (6.02,43.6) -= (0,4.0) += (0,4.0)};
\addlegendentry{Omniglot}
\addplot+[ecpgreen, mark=diamond*, mark size=1.5pt, mark options={solid}, error bars/.cd, y dir=both, y explicit, error bar style={solid, line width=0.5pt}] coordinates {(4.06,37.9) -= (0,4.5) += (0,4.8) (5.06,40.8) -= (0,4.8) += (0,4.7)};
\addlegendentry{Handwriting}
\end{axis}
\begin{axis}[at={(lev.east)}, anchor=west, xshift=12mm, width=4.75cm, height=4.2cm, tick label style={font=\scriptsize}, label style={font=\footnotesize}, title style={font=\footnotesize, yshift=-1.5mm}, ylabel style={yshift=-1.5mm}, grid=major, grid style={black!10}, cycle list={}, width=4.3cm, xmin=10, xmax=60, ymin=0, ymax=105, xlabel={Number of skills}, ylabel={Decisions (\%)}, title={(b) Time limit reached}]
\addplot+[only marks, black, mark=star, mark size=1.5pt, mark options={solid}] coordinates {(18,26.1) (22,17.3) (25,21.6) (31,31.1) (33,28.1) (41,44.4) (49,46.3) (51,59.5)};
\addplot+[only marks, ecpblue, mark=*, mark size=1.5pt, mark options={solid}] coordinates {(14,12.5) (17,24.0) (18,19.6) (33,28.6) (50,49.0) (52,52.7)};
\addplot+[only marks, ecporange, mark=triangle*, mark size=1.5pt, mark options={solid}] coordinates {(24,3.8) (25,33.7) (29,3.9) (30,46.1) (56,100.0)};
\addplot+[only marks, ecpgreen, mark=diamond*, mark size=1.5pt, mark options={solid}] coordinates {(19,6.3) (20,13.7)};
\end{axis}
\end{tikzpicture}\\[-1mm]
\pgfplotslegendfromname{scaleleg}
\caption{Results on deeper hierarchies for logit learners with $\beta=25$. (a) Gap closed by \name{} for each family and number of levels, where the error bars show 95\% confidence intervals. (b) Percentage of the decisions of \name{} for which LAO* reaches the time limit of 1 second, for each hierarchy.}
\label{fig:scaling}
\end{figure}

\paragraph{Deeper hierarchies.} To evaluate how \name{} scales with the depth of a hierarchy, we add one or two levels on top of the LabDex, JIGSAWS, Omniglot, and Handwriting hierarchies. E.g., a new skill has several laboratory tasks as its prerequisites. This gives 11 hierarchies with five or six levels and 20--56 skills, which we do not include in the 37 hierarchies as they contain the same tasks. The LabDex tasks have several steps and robot actions in common, which are shared in the deeper hierarchies, whereas the other families do not share skills across their source hierarchies. We use 100 logit learners per hierarchy with $\beta\in\{10,25\}$, and these experiments were run on two desktop computers.

\name{} has a lower cost than all the fixed curricula and than Depth on each of the 11 hierarchies for both values of $\beta$. Its mean cost is 14.1\% and 16.9\% lower than that of the best fixed curriculum for $\beta=10$ and $25$, respectively. The gap that it closes does not decrease with the number of levels for any family (Table~\ref{tab:scaling} and Fig.~\ref{fig:scaling}(a)). As adding a level also adds skills, we compare two pairs of hierarchies that contain the same tasks and differ by at most two skills. For $\beta=25$, \name{} closes 44\% of the gap with five levels and 47\% with six levels for LabDex, and 42\% and 45\% for JIGSAWS.

However, LAO* reaches the time limit more often on larger hierarchies (Fig.~\ref{fig:scaling}(b)). With 50 or more skills, it does so for 49--100\% of the decisions, in which case \name{} executes the greedy action and its cost is not guaranteed to be within a given factor of optimal. The Greedy version has only a 0.8--0.9\% higher cost than \name{} on the deeper hierarchies, and the two have almost the same cost on the largest one. A longer time limit does not change this: with 10 seconds per decision, $\beta=10$, and 15 learners per hierarchy, the cost of \name{} changes on only one of the 11 hierarchies, by 0.3\%.

\paragraph{Sensitivity of Depth.} Depth predicts that a skill is known with a probability $p$ for each skill in $\mathrm{miss}_b(s)$, and we use $p=0.7$. For $p\in\{0.3,0.5,0.9\}$ and $\beta=10$, its mean cost changes by at most 0.4\% for logit and uniform learners.

\end{document}